\pdfoutput=1
\documentclass[10pt,twocolumn,letterpaper]{article}
\usepackage[pagenumbers]{cvpr}
\usepackage[T1]{fontenc}
\usepackage{adjustbox,colortbl,array,graphicx}
\usepackage{float,placeins}
\definecolor{cvprblue}{rgb}{0.21,0.49,0.74}
\usepackage{amssymb}
\usepackage[pagebackref,breaklinks,colorlinks,allcolors=cvprblue]{hyperref}
\def\confName{CVPR}
\def\confYear{2027}

\title{Don't Judge an Answer by Its Phrasing: Atomic Supervision Makes a 0.8B Multimodal Judge General-Purpose}
\author{Shanmukha Vellamcheti \qquad Sathyanarayanan N. Aakur\\
Department of Computer Science and Software Engineering, Auburn University, Auburn, AL, USA\\
{\tt\small \{szv0080, san0028\}@auburn.edu}}
\makeatletter
\let\originalmaketitle\@maketitle
\def\@maketitle{\originalmaketitle
\begin{minipage}{\textwidth}
\centering
\includegraphics[width=\textwidth]{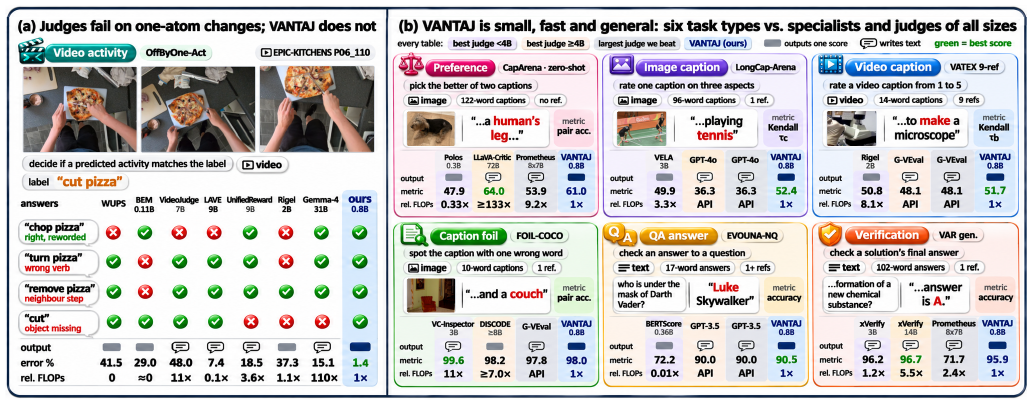}
\captionof{figure}{\textbf{One score across judging tasks.} (a) Activity examples and balanced error; checks and crosses denote correct and incorrect judge decisions. (b) Transfer to six other task types. FLOPs are relative to VANTAJ ($\geq$: lower bound); API costs are unavailable.}
\label{fig:teaser}
\end{minipage}\vspace{12pt}}
\makeatother
\begin{document}
\maketitle
\begin{abstract}
Evaluating free-form answers requires accepting changes in phrasing while detecting changes in meaning. In activity descriptions, a single changed action, object or moment can turn a correct answer into a plausible but incorrect one. Existing judges can accept an answer that names the wrong action or omits the object despite strong aggregate scores. We introduce OffByOne-Act, a diagnostic benchmark built from EPIC-KITCHENS-100, GTEA Gaze, GTEA Gaze+ and Charades that tests correct paraphrases against closely related errors. Our central idea is that supervising these atomic distinctions can support judging beyond activity recognition. We introduce VANTAJ (Versatile Atomic Nuance Training for Answer Judging, pronounced ``vantage''), a 0.8B multimodal judge trained with atomic supervision from 31 public datasets. We organize answers into comparison sets and train a shared scoring head to preserve scores across valid rewordings while distinguishing errors that change individual facts. At inference, one scalar score supports correctness decisions, preference rankings and correlation with human ratings, without task-specific heads or generated rationales. On OffByOne-Act, whose failure modes informed this supervision, VANTAJ largely resolves the tested distinctions, including on three activity datasets unseen during training. Across 24 established benchmarks, including 12 evaluated zero-shot, it supports image and video caption evaluation, caption error detection, question answering, reasoning verification and preference evaluation. VANTAJ achieves state-of-the-art results on benchmarks including LongCap-Arena, multi-reference VATEX-EVAL and EVOUNA, as well as zero-shot MOCHA and FactVC-ANet, and ranks among the top five on 16 of 24 benchmarks. On CapArena, where both judges are evaluated zero-shot, VANTAJ comes within 3.0 points of LLaVA-Critic-72B despite being 90 times smaller and requiring about 940 times fewer FLOPs on matched inputs. Atomic supervision improves performance on 23 benchmarks over matched training on raw data while keeping one shared score competitive with separate task-specific scores. These results show that atomic supervision can make a small judge effective across tasks measured by different evaluation criteria. We will release the atomic supervision dataset, OffByOne-Act benchmark and VANTAJ model upon acceptance.
\end{abstract}
\begin{figure*}[!t]
\centering
\includegraphics[width=\textwidth]{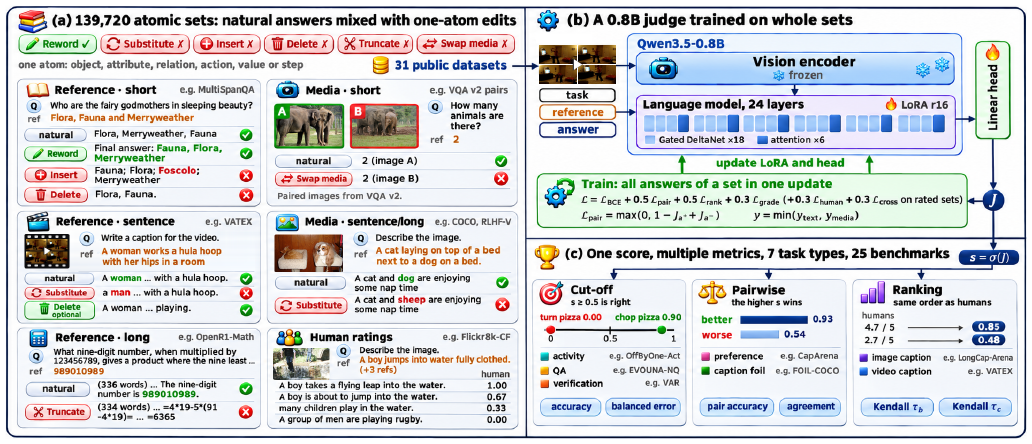}
\caption{\textbf{Atomic supervision.} (a) Answers and controlled edits form comparison sets. (b) Set-level losses train LoRA adapters and one shared head with frozen vision. (c) One score supports correctness, preferences and human ratings.}
\label{fig:method}
\end{figure*}
\section{Introduction}
Vision-language models can describe activities, caption scenes and answer questions without choosing from predefined label sets. Open-world methods also extend prediction beyond annotated relationships, as in Hallucinate, Ground, Repeat~\cite{hgr}, making reliable evaluation of unrestricted outputs increasingly important. This flexibility extends their outputs beyond a benchmark's vocabulary but makes evaluation harder. A correct answer need not use the reference wording, while changing a single word can make an answer incorrect~\cite{bem,lave}. Evaluation must therefore distinguish changes in phrasing from changes in meaning.

Activity recognition makes this distinction particularly clear. In Figure~\ref{fig:teaser}(a), \textit{chop pizza} preserves the annotated activity \textit{cut pizza}, whereas \textit{turn pizza} changes the action and \textit{remove pizza} names a neighbouring step. Existing judges can reject the valid rewording or accept these related errors, despite seeing similar words and the same scene. A judge must distinguish these cases rather than become uniformly more permissive or strict.

The same difficulty appears across tasks. A caption may assign an attribute to the wrong object, and a plausible reasoning response may reach an incorrect result. Evaluation also takes different forms: correctness decisions, comparisons between answers and agreement with graded human ratings. A general-purpose judge must support these criteria across text, images and video without reducing correctness to textual similarity.

Lexical and embedding metrics provide inexpensive comparisons~\cite{bleu,bert}, but similarity does not establish correctness. Generative judges can interpret the task and its context~\cite{llavacritic,videojudge}, yet aggregate scores can conceal errors on closely related answers. Large judges also make repeated multimodal evaluation costly. A locally usable evaluator must therefore detect small semantic errors across tasks at low inference cost.

We first examine these distinctions through OffByOne-Act, a diagnostic benchmark built from EPIC-KITCHENS-100~\cite{damen2022rescaling}, GTEA Gaze~\cite{fathi2012learning}, GTEA Gaze+~\cite{li2013learning} and Charades~\cite{sigurdsson2016hollywood}. It pairs correct activity descriptions and paraphrases with errors involving actions, objects and neighbouring steps. Comparisons across lexical metrics, general-purpose models and specialist judges expose distinctions hidden by their overall scores. These failures guide the construction of our atomic supervision.

Our central insight is that a valid rewording should preserve an answer's score, while changing a fact required for correctness should change it. We introduce VANTAJ, a 0.8B multimodal judge trained through atomic supervision. Comparison sets from 31 public datasets combine meaning-preserving variations with controlled semantic errors. Joint objectives teach correctness, relative ordering and graded quality through one scoring head. These distinctions are learned during training, so inference requires neither explicit decomposition nor a generated rationale. One scalar score supports different tasks and evaluation criteria.

VANTAJ largely resolves the distinctions exposed by OffByOne-Act. Because this diagnostic informed the supervision, we assess broader generalization on 24 established benchmarks. Figure~\ref{fig:teaser}(b) shows how the same judge extends to six other task types, using one score under different evaluation metrics at lower computational cost than most compared judges. Across 24 established benchmarks, including 12 evaluated zero-shot, VANTAJ ranks among the top five on 16 and achieves state-of-the-art results on LongCap-Arena, multi-reference VATEX-EVAL and EVOUNA, as well as zero-shot MOCHA and FactVC-ANet. Atomic supervision improves 23 of 24 benchmarks over raw training, while one shared score remains competitive with separate task-specific scores.

Our \textbf{contributions} are fourfold: (i) We introduce OffByOne-Act, a diagnostic benchmark that exposes error-specific failures of activity evaluators. (ii) We construct an atomic supervision dataset containing 268,046 examples in 139,720 comparison sets from 31 public datasets, pairing valid rewordings with controlled semantic errors. (iii) We train a compact multimodal judge whose shared score supports correctness decisions, preferences and human ratings across tasks. (iv) We demonstrate generalization across 24 established benchmarks, with controlled evidence for atomic supervision and an inference-cost analysis showing about 940$\times$ fewer FLOPs than LLaVA-Critic-72B on matched CapArena inputs.
\section{Related Work}
\noindent\textbf{Evaluating Free-Form Answers.}
WUPS and BERTScore allow matches beyond exact wording through word similarity and contextual representations~\cite{wups,wu_palmer,bert}. CLIPScore, EMScore and PAC-S assess visual--textual agreement~\cite{clipscore,emscore,pacs}, while Polos and DENEB learn caption quality from human judgments~\cite{polos,deneb}. FLEUR scores and explains captions without references~\cite{fleur}. BEM and PEDANTS assess answer equivalence~\cite{bem,pedants}, and LAVE uses language-model judgments~\cite{lave}. VANTAJ learns to distinguish valid rewordings from changes to facts required for correctness.

\noindent\textbf{Fine-Grained Activity Evaluation.}
EPIC-KITCHENS-100, GTEA Gaze, GTEA Gaze+ and Charades annotate activities and interacting objects~\cite{damen2022rescaling,fathi2012learning,li2013learning,sigurdsson2016hollywood}. ProbRes evaluates free-form activity predictions using WUPS~\cite{probres,wups}. Winoground, ARO and SugarCrepe test compositional distinctions~\cite{winoground,aro,sugarcrepe}, while VITATECS tests temporal distinctions~\cite{vitatecs} and CVT-Bench examines spatial consistency under viewpoint changes~\cite{cvtbench}. FOIL and FactVC study factual errors in image and video descriptions~\cite{foil,factvc}; VC-Inspector constructs controlled caption errors for evaluator training~\cite{vcinspect}. OffByOne-Act tests activity judges directly, pairing correct paraphrases with action substitutions, object substitutions and descriptions of neighbouring steps.

\noindent\textbf{Multimodal Judges and Reward Models.}
LLaVA-Critic and UnifiedReward assess responses across multimodal tasks~\cite{llavacritic,unified}, while VideoJudge specializes in video-conditioned answers~\cite{videojudge}. VideoCon learns video--language entailment from captions with altered entities, actions or event order~\cite{videocon}. VQAScore uses answer probabilities to measure visual alignment~\cite{vqascore}, and VideoScore learns several aspects of generated-video quality~\cite{videoscore}. VANTAJ trains a compact judge through controlled comparisons across tasks and produces a score without generating a rationale.

\noindent\textbf{Atomic Decomposition and Supervision.}
FActScore verifies atomic claims~\cite{factscore}, while TIFA, DSG and ATOM use decomposed questions or criteria to assess visual support~\cite{tifa,dsg,atom}. BLEURT, VitaminC, VideoCon and VC-Inspector use controlled textual or factual changes as training supervision~\cite{bleurt,vitaminc,videocon,vcinspect}. VANTAJ groups valid rewordings and semantic errors into comparison sets across tasks. These sets supervise one scoring head during training, without explicit decomposition at inference.

\noindent\textbf{Shared Scoring Across Tasks.}
UniEval expresses quality dimensions as Boolean questions~\cite{unieval}, AlignScore learns a common alignment function across text tasks~\cite{align}, and UnifiedReward supports pointwise scoring and pairwise ranking across visual tasks~\cite{unified}. VANTAJ uses atomic supervision to train one scalar output for correctness decisions, preference comparisons and agreement with human ratings across text, images and video.
\begin{table*}[!t]
\begingroup\captionsetup{type=table}\centering\footnotesize\setlength{\tabcolsep}{3.4pt}
\resizebox{\linewidth}{!}{\begin{tabular}{@{}llc|c|ccc|ccccc|c@{}}\toprule
Judge & Size & AUC & seen & \multicolumn{3}{c|}{zero-shot for ours} & \multicolumn{5}{c|}{AUC: right answers vs.\ each error type} & Mean\\
 & & overall & EPIC & Gaze+ & GTEA & Charades & Both wrong & Wrong object & Wrong verb & Neighbour step & No object & \\\midrule
\rowcolor{gray!12}\multicolumn{13}{@{}l}{\textit{Text match}}\\
BERTScore & 0.4B & 75.6 & 78.9 & 95.7 & 92.9 & 34.9 & 86.6 & 70.3 & 56.6 & 78.3 & \underline{91.6} & 76.7\\
BEM & 0.1B & 81.3 & 81.6 & 94.8 & 90.3 & 58.5 & 96.1 & 78.1 & 63.9 & 87.5 & 79.3 & 81.0\\
\rowcolor{gray!12}\multicolumn{13}{@{}l}{\textit{Text LLM judges}}\\
LAVE (Flan-T5-XXL) & 11B & 83.6 & 81.5 & 85.6 & 85.0 & 82.3 & 96.6 & 92.8 & 81.5 & 92.9 & 49.0 & 82.6\\
LAVE (Qwen3.5-9B) & 9B & 92.3 & 79.8 & \underline{99.4} & 90.7 & \underline{99.1} & 93.1 & 93.0 & 92.6 & 92.8 & 89.8 & 92.3\\
\rowcolor{gray!12}\multicolumn{13}{@{}l}{\textit{Video LLMs, prompted yes/no}}\\
Qwen3.5 & 0.8B & 81.6 & 79.9 & 86.0 & 85.3 & 75.3 & 94.0 & 92.4 & 67.0 & 89.0 & 62.8 & 81.0\\
Qwen3.8 & 27B & \underline{96.4} & 93.0 & \underline{99.6} & \underline{99.4} & 93.5 & \underline{99.8} & \underline{99.0} & \underline{96.4} & \underline{98.2} & 83.6 & \underline{95.4}\\
Qwen3.5-A10B & 122B & \underline{95.3} & 93.0 & 98.2 & 98.1 & 91.9 & \underline{99.4} & \underline{98.0} & 92.2 & 97.4 & 86.2 & 94.6\\
\rowcolor{gray!12}\multicolumn{13}{@{}l}{\textit{Trained judges and reward models}}\\
UnifiedReward 2.0 & 9B & 95.1 & 92.6 & 94.5 & 98.0 & \underline{95.3} & 97.6 & 95.0 & 94.6 & 97.0 & \underline{91.1} & \underline{95.1}\\
VideoJudge & 3B & 84.8 & 82.0 & 88.7 & 85.8 & 82.5 & 97.6 & 94.4 & 75.6 & 91.7 & 59.2 & 83.7\\
LLaVA-Critic-R1 & 7B & 93.6 & 88.2 & 97.0 & 96.0 & 93.3 & 97.5 & 95.9 & 90.6 & 95.8 & 86.4 & 93.2\\
\midrule\rowcolor{green!8}\textbf{VANTAJ (ours)} & 0.8B & \textbf{99.95} & \textbf{99.96} & \textbf{99.88} & \textbf{100.00} & \textbf{99.98} & \textbf{100.00} & \textbf{99.82} & \textbf{99.98} & \textbf{99.98} & \textbf{99.99} & \textbf{99.95}\\
\rowcolor{green!8}\quad\textit{Each error type held out}$^\dagger$ & 0.8B & -- & -- & -- & -- & -- & 99.98 & 98.85 & 99.37 & 99.97 & 90.81 & 97.80\\
\bottomrule\end{tabular}}
\caption{\textbf{Diagnosing activity-judging errors with OffByOne-Act.} AUC (\%); overall and error-type scores average four datasets, while Mean averages five error types. VANTAJ tests whether supervision informed by these failures resolves them. Gaze, Gaze+ and Charades are unseen during training. Selected baselines; full results are in Appendix~\ref{sec:s_bench}. Bold: best; underlined: top three. $^\dagger$Each error column uses a separate model trained without that type of EPIC comparison; the row is not ranked.}\label{tab:bench}
\endgroup
\end{table*}
\section{OffByOne-Act: Diagnosing Fine-Grained Activity Judging}
OffByOne-Act tests whether an evaluator accepts correct activity descriptions while rejecting closely related errors. It contains 4,651 examples constructed from official annotations across EPIC-KITCHENS-100, GTEA Gaze, GTEA Gaze+ and Charades.

\subsection{Benchmark Construction}
We construct the benchmark programmatically using fixed rules~\cite{foil} applied to EPIC-KITCHENS-100 narrations, GTEA Gaze and GTEA Gaze+ action and object annotations, and Charades activity labels~\cite{damen2022rescaling,fathi2012learning,li2013learning,sigurdsson2016hollywood}. Each rule specifies a candidate transformation and its correctness label. Correct candidates copy the reference or use permitted synonyms; incorrect candidates alter or omit annotated content. Each example is traceable to its source annotation and transformation rule.

Incorrect candidates cover five error types: changing the object, changing the action, changing both, naming a neighbouring step, and omitting a required object. The first three test sensitivity to the components of an activity. Neighbouring-step errors test descriptions that fit the surrounding scene but name a different annotated event. Object omissions test whether an evaluator accepts an incomplete answer.

Correctness follows official action and object categories, accepted alternatives and WordNet relations~\cite{wordnet}. Matching any valid reference counts as correct, including a neighbouring description that also matches the target. Objects are required only when specified by the reference. We exclude examples with conflicting construction labels and EPIC videos used for judge training. GTEA Gaze, GTEA Gaze+ and Charades contribute no training examples.

\subsection{Evaluation Protocol}
Each evaluator scores a candidate description against the reference activity. Text metrics and text judges receive the descriptions, while multimodal judges additionally receive the corresponding visual input through their native interfaces. When a clip has several valid references, we retain the highest score across them. Video LLMs receive the same yes/no question at every model size.

We report the area under the receiver operating characteristic curve (AUC), which measures how well the scores separate correct from incorrect candidates without choosing a decision threshold. Overall AUC compares correct candidates against all five error types. We also report AUC separately for each error type against the correct candidates, exposing distinctions that an aggregate score can hide.

Scores are computed within each dataset and then averaged equally across the four datasets. The error-type mean gives equal weight to the five error categories. No additional acceptance or rejection rules are applied to judge outputs.
\section{VANTAJ: Learning to Judge Atomic Differences}
\noindent\textbf{Problem Formulation.}
We consider judging free-form answers across tasks with different evaluation criteria. Given a task question $q$, supporting evidence $e$ and a candidate answer $a$, the objective is to learn a scalar scoring function $J_\theta(q,e,a)$. Evidence may contain a reference answer, visual input or both. The score should distinguish correct answers from semantic errors while accepting equivalent phrasings. Where answers admit graded quality, it should also preserve their relative order. We seek one scoring function that supports correctness decisions, preference comparisons and agreement with human ratings without task-specific heads. VANTAJ learns these distinctions through atomic comparison sets and joint supervision.

\subsection{Atomic Supervision: Data}
We draw supervision from 31 public datasets and rule-generated structured examples, using source annotations and fixed construction rules, and remove every training example that shares an image, video or question with an evaluation benchmark. Appendix~\ref{sec:s_data} lists the datasets, construction details and overlap checks.

\noindent\textbf{Atomic comparison sets.}
We define an atom as a checkable part of an answer, such as an object, attribute, relation, action or numerical value. Starting from a source example, we group its original candidates with controlled variations into a comparison set (Figure~\ref{fig:method}(a)). Meaning-preserving variations change how an answer is expressed while retaining its correctness. These include synonym substitutions, equivalent numerical forms and alternative answer formats. Meaning-changing variations substitute an atom, insert unsupported content or remove information required by the task. For example, \emph{shut the drawer} preserves the meaning of \emph{close the drawer}, whereas \emph{open the drawer} changes the action and \emph{close the cupboard} changes the object. Comparing these candidates keeps the surrounding context fixed while exposing the distinction the judge must learn.

\noindent\textbf{Task-dependent correctness.}
The effect of an edit depends on what the task requires. Removing a required answer component makes a response incomplete, whereas removing an optional caption detail can preserve correctness while reducing its quality rating. For reasoning responses, equivalent final-answer forms remain correct, while truncation before the required result produces an incomplete answer. Media comparisons can retain the same text while changing the associated image or video, using the available annotations to determine whether the description remains supported. We retain comparisons only where the source annotations or construction rules establish their labels.

\noindent\textbf{Visual judgments.}
Activity narrations provide comparisons that change the action, object or moment~\cite{damen2022rescaling}. Caption datasets and human ratings distinguish factual errors from differences in informativeness~\cite{coco,polos}. Annotated corrections, object substitutions and role swaps expose unsupported claims, while complementary images and clips test whether an answer remains valid when the visual evidence changes~\cite{rlhfv,vqa2}. Visual question answering adds equivalent and incorrect answers to the same question and image.

\noindent\textbf{Answer equivalence and reasoning.}
Short, multipart and multiple-choice answers teach paraphrase equivalence, completeness and correspondence between option letters and answer text~\cite{squad,multispanqa,arc}. Numerical answers, chemical formulas and structured sequences teach equivalent representations and required elements~\cite{math,pubchem}. Correct and incorrect solutions support reasoning verification, including equivalent final answers and responses truncated before the required result~\cite{openr1math,xverify}.

\noindent\textbf{Linguistic variation.}
Entailment, paraphrase and factual-consistency datasets add naturally occurring differences in wording and meaning to the controlled edits~\cite{multinli,paws,vitaminc}.

\noindent\textbf{Combining supervision.}
Constructed comparisons are combined with original labeled examples and human-rated responses to retain natural variation and graded quality judgments. The collection contains 268,046 examples in 139,720 sets. All members of a set are processed within the same update so their scores can be compared directly.
\begin{table}[!tbp]\centering\footnotesize\setlength{\tabcolsep}{1.5pt}\renewcommand{\arraystretch}{1.0}
\resizebox{\linewidth}{!}{\begin{tabular}{@{}l c c|c c c|c|l@{}}\toprule
& & \textbf{Ours} & \multicolumn{3}{c|}{Rank, smaller than} & Any & Largest\\
Benchmark & Met. & 0.8B & $<$2B & $<$4B & $<$8B & size & beaten\\
\midrule\rowcolor{gray!15}\multicolumn{8}{@{}l}{\textit{Preference}}\\
VL-RewardBench~\cite{vrb} & m-acc & 60.5 & \textbf{1}{\tiny /1} & \underline{3}{\tiny /3} & 26{\tiny /31} & 47{\tiny /71} & {\scriptsize Gemini-1.5-Flash}\\
\midrule\rowcolor{gray!15}\multicolumn{8}{@{}l}{\textit{Image captions}}\\
Polaris$^a$~\cite{polos} & $\tau_c$ & 62.2 & \underline{2}{\tiny /17} & \underline{2}{\tiny /17} & \underline{2}{\tiny /17} & \underline{2}{\tiny /20} & {\scriptsize EXPERT {\tiny 13.35B}}\\
Nebula~\cite{deneb} & $\tau_c$ & 56.9 & \textbf{1}{\tiny /10} & \underline{2}{\tiny /11} & \underline{2}{\tiny /11} & \underline{2}{\tiny /15} & {\scriptsize GPT-4o}\\
LongCap-Arena~\cite{vela} & $\tau_c$ & 52.4 & \textbf{1}{\tiny /6} & \textbf{1}{\tiny /7} & \textbf{1}{\tiny /7} & \textbf{1}{\tiny /9} & {\scriptsize GPT-4o}\\
\midrule\rowcolor{gray!15}\multicolumn{8}{@{}l}{\textit{Video captions}}\\
VATEX 1-ref~\cite{emscore} & $\tau_b$ & 44.8 & \textbf{1}{\tiny /4} & \underline{2}{\tiny /5} & \underline{2}{\tiny /6} & \underline{3}{\tiny /7} & {\scriptsize VC-Inspector {\tiny 7B}}\\
VATEX 9-ref~\cite{emscore} & $\tau_b$ & 51.7 & \textbf{1}{\tiny /4} & \textbf{1}{\tiny /5} & \textbf{1}{\tiny /5} & \textbf{1}{\tiny /6} & {\scriptsize GPT-4o$^g$}\\
\midrule\rowcolor{gray!15}\multicolumn{8}{@{}l}{\textit{Caption foils}}\\
FOIL-COCO~\cite{foil} & pair & 98.0 & \textbf{1}{\tiny /11} & \underline{3}{\tiny /13} & \underline{3}{\tiny /13} & \underline{4}{\tiny /17} & {\scriptsize GPT-4o$^g$}\\
\midrule\rowcolor{gray!15}\multicolumn{8}{@{}l}{\textit{QA answers}}\\
LAVE~\cite{lave} & $\rho$ & 71.82 & \textbf{1}{\tiny /7} & \textbf{1}{\tiny /7} & \textbf{1}{\tiny /7} & \textbf{1}{\tiny /10} & {\scriptsize GPT-3.5}\\
EVOUNA-NQ~\cite{evouna} & acc & 90.5 & \textbf{1}{\tiny /4} & \textbf{1}{\tiny /4} & \textbf{1}{\tiny /4} & \textbf{1}{\tiny /6} & {\scriptsize GPT-3.5}\\
EVOUNA-TQ~\cite{evouna} & acc & 95.7 & \textbf{1}{\tiny /3} & \textbf{1}{\tiny /3} & \textbf{1}{\tiny /3} & \textbf{1}{\tiny /5} & {\scriptsize GPT-3.5}\\
\midrule\rowcolor{gray!15}\multicolumn{8}{@{}l}{\textit{Reasoning verification}}\\
VAR test~\cite{xverify} & acc & 96.3 & \underline{2}{\tiny /4} & \underline{3}{\tiny /5} & \underline{4}{\tiny /6} & \underline{8}{\tiny /16} & {\scriptsize Prometheus {\tiny 47B}}\\
VAR gen.~\cite{xverify} & acc & 95.9 & \textbf{1}{\tiny /4} & \underline{2}{\tiny /5} & \underline{3}{\tiny /6} & \underline{7}{\tiny /16} & {\scriptsize Prometheus {\tiny 47B}}\\
\midrule
\multicolumn{3}{@{}l|}{Rank 1} & \textbf{10} & \textbf{5} & \textbf{5} & \textbf{5} & \\
\multicolumn{3}{@{}l|}{Top 3 or $\leq$3 pts} & \textbf{12} & \textbf{12} & \textbf{11} & \textbf{11} & \\
\bottomrule\end{tabular}}
\caption{\textbf{In-domain results on 12 benchmarks.} Rank/N counts eligible systems, including ours. Bold: first; underlined: top three or within three points of the leader (gap rounded to one decimal). $^a$BEiTScore trains on half of Polaris test; excluding it, we rank first. $^g$G-VEval. Our LAVE score uses the question images, while LAVE baselines use text only; with text only, VANTAJ scores 70.35 and still ranks first. VATEX-EVAL uses the 2,581 of 3,000 videos that remain available; Rigel was re-run on these, other rows are as published. Full comparisons are in Appendix~\ref{sec:s_full}.}\label{tab:cr_id}
\end{table}
\subsection{Atomic Supervision: Learning}
We train the scoring function $J_\theta(q,e,a)$ to distinguish correctness, preserve annotated quality orderings and agree with human ratings. A linear head reads the backbone's final-token representation $h_i$, giving $J_i=w^\top h_i+b$ and $s_i=\sigma(J_i)$ (Figure~\ref{fig:method}(b)). All losses supervise this same score:
\begin{equation}
\begin{aligned}
\mathcal{L}={}&\mathcal{L}_{\mathrm{BCE}}
+0.5\mathcal{L}_{\mathrm{pair}}
+0.5\mathcal{L}_{\mathrm{rank}}\\
&+0.3\mathcal{L}_{\mathrm{grade}}
+0.3\mathcal{L}_{\mathrm{human}}
+0.3\mathcal{L}_{\mathrm{cross}}.
\end{aligned}
\label{eq:atomic_joint}
\end{equation}
Each term uses only examples with its required annotations. Below, $[x]_+=\max(0,x)$ and $\ell(z,y)=-y\log\sigma(z)-(1-y)\log(1-\sigma(z))$. Brackets denote masked aggregation over eligible examples or pairs; sampling and normalization details are in Appendix~\ref{sec:s_loss}.

\noindent\textbf{Correctness and atomic contrasts.}
The correctness loss teaches the judge to accept valid rewordings and reject edits that change required facts:
\begin{equation}
\mathcal L_{\mathrm{BCE}}=
\sum_{c\in\{\mathrm{text},\mathrm{media}\}}\alpha_c
\left\langle\ell(J_i,y_i)\right\rangle_{i\in\mathcal B_c}.
\label{eq:atomic_bce}
\end{equation}
Here $\mathcal B_c$ contains examples with text or media correctness labels, weighted by $\alpha_{\mathrm{text}}=1$ and $\alpha_{\mathrm{media}}=0.5$. If both labels are present, $y_i$ is their minimum. Valid rewordings retain the correctness target, without an explicit penalty forcing identical scores.
The atomic pair loss separates a preferred answer from its designated lower-quality counterpart:
\begin{equation}
\mathcal L_{\mathrm{pair}}=
\left\langle[1-J_i+J_j]_+\right\rangle_{(i,j)\in\mathcal P},
\label{eq:atomic_pair}
\end{equation}
where $\mathcal P$ contains the annotated preferred--other pairs.

\noindent\textbf{Relative order and graded quality.}
The ranking loss orders all eligible pairs within an atomic set, so an answer missing optional detail can remain correct but score below a more informative answer:
\begin{equation}
\mathcal L_{\mathrm{rank}}=
\left\langle[1-J_i+J_j]_+\right\rangle_{(i,j)\in\mathcal R}.
\label{eq:atomic_rank}
\end{equation}
Pairs in $\mathcal R$ share a comparison set and satisfy $r_i>r_j$, using an explicit annotated rank or, when applicable, the quality grade.
The grade loss places wrong, partly correct and correct answers on an ordered scale:
\begin{equation}
\mathcal L_{\mathrm{grade}}=
\left\langle\sum_{k=0}^{1}\ell(J_i-b_k,\mathbf 1[g_i>k])\right\rangle_{i\in\mathcal G}.
\label{eq:atomic_grade}
\end{equation}
Here $g_i\in\{0,1,2\}$ and $b_0\leq b_1$ are learned thresholds. Human-rated examples use the following loss instead.

\noindent\textbf{Human ratings within and across examples.}
The human-rating loss teaches graded quality while retaining variation among raters:
\begin{equation}
\mathcal L_{\mathrm{human}}=
\left\langle\sum_{k=0}^{3}\ell(J_i-d_k,t_{ik})\right\rangle_{i\in\mathcal H},
\label{eq:atomic_human}
\end{equation}
with four learned ordered thresholds $d_k$. For normalized individual ratings $u_{i\ell}$, $t_{ik}=n_i^{-1}\sum_{\ell=1}^{n_i}\mathbf 1[\operatorname{round}(4u_{i\ell})>k]$. If only the mean $u_i$ is available, $t_{ik}=\operatorname{clip}(4u_i-k,0,1)$.
The cross-example loss makes scores reflect human preferences across different images or clips, not only within one example:
\begin{equation}
\mathcal L_{\mathrm{cross}}=
\left\langle[4|u_i-u_j|-s_{ij}(J_i-\bar J_j)]_+\right\rangle_{(i,j)\in\mathcal C},
\label{eq:atomic_cross}
\end{equation}
where $s_{ij}=\operatorname{sgn}(u_i-u_j)$. Pairs in $\mathcal C$ come from the same rating source but different media, with a rating gap of at least $0.0625$. The stored score $\bar J_j$ receives no gradient. Larger rating differences require larger score differences.
\begin{table}[!tbp]\centering\footnotesize\setlength{\tabcolsep}{1.5pt}\renewcommand{\arraystretch}{1.0}
\resizebox{\linewidth}{!}{\begin{tabular}{@{}l c c|c c c|c|l@{}}\toprule
& & \textbf{Ours} & \multicolumn{3}{c|}{Rank, smaller than} & Any & Largest\\
Benchmark & Met. & 0.8B & $<$2B & $<$4B & $<$8B & size & beaten\\
\midrule\rowcolor{gray!15}\multicolumn{8}{@{}l}{\textit{Preference}}\\
MM-RewardBench~\cite{mmrb} & m-acc & 60.7 & \textbf{1}{\tiny /1} & \textbf{1}{\tiny /1} & 15{\tiny /15} & 29{\tiny /33} & {\scriptsize Aria {\tiny 25B}}\\
CapArena$^c$~\cite{caparena} & agr & 61.0 & \textbf{1}{\tiny /10} & \textbf{1}{\tiny /10} & \textbf{1}{\tiny /10} & \underline{5}{\tiny /20} & {\scriptsize Prometheus {\tiny 47B}}\\
\midrule\rowcolor{gray!15}\multicolumn{8}{@{}l}{\textit{Video captions}}\\
MSVD-Eval~\cite{gveval} & $\tau_c$ & 59.0 & \textbf{1}{\tiny /9} & \textbf{1}{\tiny /9} & \textbf{1}{\tiny /9} & \underline{2}{\tiny /11} & {\scriptsize CLAIR}\\
FactVC-ANet~\cite{factvc} & $r$ & 69.7 & \textbf{1}{\tiny /3} & \textbf{1}{\tiny /4} & \textbf{1}{\tiny /4} & \textbf{1}{\tiny /5} & {\scriptsize GPT-4o$^g$}\\
FactVC-YC2~\cite{factvc} & $r$ & 65.7 & \textbf{1}{\tiny /3} & \textbf{1}{\tiny /4} & \textbf{1}{\tiny /4} & \underline{2}{\tiny /5} & {\scriptsize Rigel {\tiny 2B}}\\
\midrule\rowcolor{gray!15}\multicolumn{8}{@{}l}{\textit{Caption foils}}\\
ANet-FOIL~\cite{emscore} & pair & 96.0 & \textbf{1}{\tiny /5} & \underline{2}{\tiny /6} & \underline{2}{\tiny /6} & \underline{2}{\tiny /6} & {\scriptsize RefPAC-S {\tiny 0.43B}}\\
\midrule\rowcolor{gray!15}\multicolumn{8}{@{}l}{\textit{QA answers}}\\
MOCHA~\cite{mocha} & $r$ & 75.0 & \textbf{1}{\tiny /6} & \textbf{1}{\tiny /6} & \textbf{1}{\tiny /6} & \textbf{1}{\tiny /6} & {\scriptsize BERTScore {\tiny 0.36B}}\\
\midrule\rowcolor{gray!15}\multicolumn{8}{@{}l}{\textit{Reasoning verification}}\\
VerifyBench~\cite{verify} & acc & 94.9 & \textbf{1}{\tiny /3} & \textbf{1}{\tiny /5} & \underline{3}{\tiny /11} & \underline{11}{\tiny /33} & {\scriptsize GPT-4o-mini}\\
VerifyBench-Hard~\cite{verify} & acc & 86.9 & \textbf{1}{\tiny /3} & \textbf{1}{\tiny /5} & 4{\tiny /11} & 14{\tiny /30} & {\scriptsize GPT-4o}\\
VerifierBench~\cite{compass} & m-acc & 82.6 & \textbf{1}{\tiny /2} & \textbf{1}{\tiny /2} & \underline{3}{\tiny /6} & 12{\tiny /26} & {\scriptsize GPT-4.1}\\
AM MMLU-Pro~\cite{am} & $\pi$ & 83.4 & \textbf{1}{\tiny /3} & \textbf{1}{\tiny /3} & \textbf{1}{\tiny /5} & \underline{3}{\tiny /8} & {\scriptsize o4-mini$^f$}\\
AM GPQA~\cite{am} & $\pi$ & 78.6 & \underline{2}{\tiny /3} & \underline{2}{\tiny /3} & 4{\tiny /5} & 6{\tiny /8} & {\scriptsize o4-mini$^f$}\\
\midrule
\multicolumn{3}{@{}l|}{Rank 1} & \textbf{11} & \textbf{10} & \textbf{6} & \textbf{2} & \\
\multicolumn{3}{@{}l|}{Top 3 or $\leq$3 pts} & \textbf{12} & \textbf{12} & \textbf{9} & \textbf{8} & \\
\bottomrule\end{tabular}}
\caption{\textbf{Zero-shot results on 12 benchmarks.} Compared against zero-shot baselines. Ranking and highlighting follow Table~\ref{tab:cr_id}. $^c$Includes Qwen2.5-VL of unstated size (62.5). $^f$Without reference text. $^g$G-VEval. Full comparisons are in Appendix~\ref{sec:s_full}.}\label{tab:cr_zs}
\end{table}
\subsection{Training and Inference}
\noindent\textbf{Training.}
We initialize VANTAJ from Qwen3.5-0.8B~\cite{qwen3508} and adapt its language backbone with LoRA~\cite{hu2021lora} while keeping the vision encoder frozen. The adapters, shared scoring head and ordinal thresholds are trained jointly with the objective above. We use LoRA rank 16 and scaling factor 32, with learning rates of $2\times10^{-4}$ for the adapters and $10^{-3}$ for the scoring head. Training runs for 3,000 updates, processing every comparison set twice and keeping its members within the same update.

\noindent\textbf{Input representation.}
The judge receives the task question, available reference text and candidate answer, together with visual evidence when provided. Images pass through the frozen vision encoder. For video inputs, we arrange four frames spanning the clip into a $2\times2$ image grid. The language backbone processes the visual and text representations together, and the shared head reads the final-token representation.

\noindent\textbf{Inference across tasks and metrics.}
VANTAJ produces one scalar score without generating an explanation or reasoning trace. The same score supports correctness decisions, pairwise comparisons and agreement with human ratings (Figure~\ref{fig:method}(c)), without selecting or fitting task-specific heads. Atomic comparison sets are used only during training. For correctness decisions, we threshold the score at 0.5. For preference comparisons, we select the answer with the higher score. For graded evaluation, we measure correlation with human ratings.
\begin{figure*}[!t]
\centering
\includegraphics[width=\textwidth]{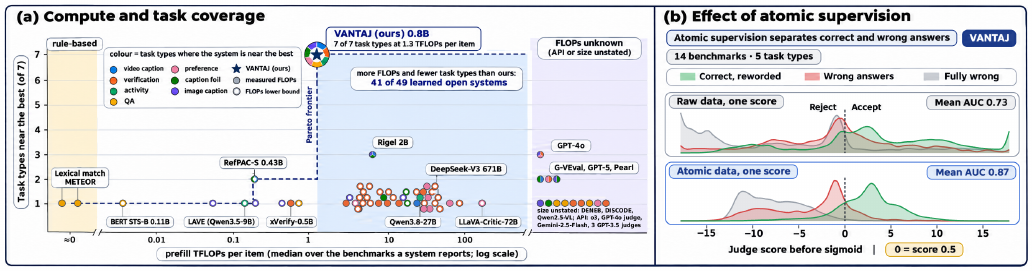}
\caption{\textbf{Compute, coverage and score separation.} (a) A task type counts when a judge ranks in the top three or comes within three points of the best on at least one benchmark; activity uses balanced error. Cost is median analytical prefill TFLOPs per item. Hollow markers indicate lower bounds. (b) Score densities across 14 benchmarks, weighted equally across five task types. The wrong-answer group includes near misses and wrong verification answers. The dashed line marks the 0.5 score cutoff.}
\label{fig:compute}
\end{figure*}
\section{Experimental Evaluation}
We first evaluate whether VANTAJ distinguishes correct activity descriptions from closely related errors. We then examine generalization across judging tasks, inference cost and the contributions of atomic supervision and the shared scoring head.

\noindent\textbf{Evaluation setup.}
We compare VANTAJ with lexical and embedding metrics, prompted language and vision-language models, and trained specialist judges. OffByOne-Act measures fine-grained activity judging through the area under the receiver operating characteristic curve (AUC)~\cite{hanley1982}. The established benchmarks use accuracy (acc), macro or domain-mean accuracy (m-acc), pairwise accuracy (pair), preference agreement (agr), Pearson's $r$~\cite{pearson1895}, Spearman's $\rho$~\cite{spearman1904}, Kendall's $\tau_b$~\cite{kendall1945} and $\tau_c$~\cite{stuart1953}, or Scott's $\pi$~\cite{scott1955}. We follow each benchmark's metric definition and scale scores by 100. We evaluate the same VANTAJ checkpoint and shared scoring head throughout, separating in-domain results from benchmarks evaluated without benchmark-specific training. We train two seeds and report the second in Appendix~\ref{sec:s_seed}.

\subsection{Fine-Grained Activity Evaluation}
\noindent\textbf{Failures of existing evaluators.}
We evaluate 31 baseline judges spanning text metrics, text LLMs, video LLMs and trained multimodal judges. Table~\ref{tab:bench} shows selected baselines; full results are in Appendix~\ref{sec:s_bench}. Their per-type scores reveal failures that overall AUC hides, and the weak type differs by judge. Qwen3.8-27B reaches 99.8 AUC when both action and object are wrong but 83.6 when the object is omitted. BERTScore instead handles object omissions (91.6) but is near chance on wrong actions (56.6).

\noindent\textbf{Learning the diagnosed distinctions.}
These five error types guided the activity comparisons in our training data, and VANTAJ reaches at least 99.8 AUC on every type (Table~\ref{tab:bench}). Because the diagnostic shaped the supervision, we test whether each result needs training examples of that type. Five additional models each omit the EPIC comparisons of one error type but keep comparable atomic edits from other tasks. Four held-out types still reach 98.9--100.0 AUC, whereas object omissions fall to 90.8. Most distinctions therefore transfer from related supervision, but incomplete activity descriptions benefit from direct examples.

\noindent\textbf{Transfer across activity datasets.}
All activity supervision comes from EPIC-KITCHENS-100. On two other egocentric kitchen collections, GTEA Gaze and GTEA Gaze+, and on third-person home videos from Charades, VANTAJ reaches 99.9--100.0 AUC, above every baseline.
\subsection{Generalization Across Judging Tasks}
We compare the same VANTAJ checkpoint and scoring head with 194 baseline systems across 24 established benchmarks. Tables~\ref{tab:cr_id} and~\ref{tab:cr_zs} separate in-domain and zero-shot evaluation across caption quality, caption errors, question answering, reasoning verification and response preferences. Published scores are often closely spaced: on 11 of the 24 benchmarks, the three strongest baselines lie within three points of one another. We therefore highlight results that rank in the top three or lie within three points of the leader. Full scores for all compared baselines on every benchmark are provided in Appendix~\ref{sec:s_full}.

\noindent\textbf{Performance across evaluation criteria.}
VANTAJ leads the compared methods on LongCap-Arena, multi-reference VATEX-EVAL, LAVE and both EVOUNA benchmarks. These results span agreement with graded human ratings and binary answer correctness. It also ranks second on Polaris and Nebula. Nebula is reported as in-domain because it extends Polaris, which is part of our training data. Across both tables, VANTAJ ranks first among compared models below 2B parameters on 21 of 24 benchmarks.

\noindent\textbf{Zero-shot transfer.}
Without benchmark-specific training, VANTAJ achieves the highest Pearson correlation among the compared zero-shot methods on MOCHA and FactVC-ANet. It ranks second on MSVD-Eval, FactVC-YC2 and ActivityNet-FOIL. These benchmarks test different judgments: caption quality, factual consistency, incorrect descriptions and answer quality. It also exceeds GPT-4o on VerifyBench-Hard and GPT-4.1 on VerifierBench in the reported comparisons.
\subsection{Computational Cost}
\noindent\textbf{Cost across judging tasks.}
Figure~\ref{fig:compute}(a) compares computational cost with performance across seven task types: activity descriptions, image captions, video captions, caption errors, question answering, answer verification and response preferences. We count a task type when a judge ranks in the top three or comes within three points of the best score on at least one benchmark of that type. VANTAJ meets this criterion on all seven at a median input-processing cost of 1.3 TFLOPs per item. Of the 49 learned open systems compared, 41 require more computation while meeting this criterion on fewer task types. For activity descriptions, we use balanced error on OffByOne-Act.

\noindent\textbf{Comparison with larger judges.}
VANTAJ requires about 940 times fewer FLOPs than a large general-purpose multimodal judge such as LLaVA-Critic-72B on matched CapArena inputs. Yet on CapArena, where both are evaluated zero-shot, VANTAJ scores 61.0 against LLaVA-Critic's 64.0, a gap of only 3.0 points despite being 90 times smaller. Predicting a scalar score directly also avoids text generation, reducing inference cost even relative to the same 0.8B backbone used as a generative judge. On the matched image example, VANTAJ takes 0.054 seconds, compared with 0.288 for UnifiedReward-0.5B and 0.084 for Rigel-2B on the same GPU. Appendix~\ref{sec:s_lat} reports measured latency for image and video inputs.

\subsection{Ablation Studies}
\begin{table}[!tbp]\centering\scriptsize\setlength{\tabcolsep}{3pt}
\begin{adjustbox}{max width=\columnwidth}
\begin{tabular}{@{}lrr|>{\columncolor{cvprblue!10}}rr|r@{}}\toprule
& \multicolumn{2}{c|}{Raw supervision} & \multicolumn{2}{c|}{Atomic supervision} & Natural\\
Benchmark & One & Separate & \textbf{One (ours)} & Separate & negatives\\\midrule
CapArena & 61.5 & \textbf{61.8} & \textbf{61.0} & 59.7 & 61.7\\
VL-RewardBench & \textbf{47.4} & 46.9 & \textbf{60.5} & 59.0 & 50.7\\
MOCHA & \textbf{39.3} & 39.1 & \textbf{75.0} & 74.7 & 70.2\\
AM MMLU-Pro & 57.7 & \textbf{58.7} & \textbf{83.4} & 81.1 & 69.3\\
AM GPQA & 31.7 & \textbf{47.2} & 78.6 & \textbf{81.2} & 54.6\\
VerifierBench & 72.9 & \textbf{73.8} & \textbf{82.6} & 79.7 & 69.4\\
FOIL-COCO & 89.8 & \textbf{93.6} & 98.0 & \textbf{98.1} & 95.9\\
LongCap-Arena & 48.8 & \textbf{49.1} & \textbf{52.4} & \textbf{52.4} & 52.4\\
MSVD-Eval & 53.4 & \textbf{56.4} & \textbf{59.0} & 57.5 & 57.7\\
FactVC-YC2 & 60.2 & \textbf{61.7} & 65.7 & \textbf{68.2} & 68.8\\
OffByOne-Act & 64.68 & \textbf{65.00} & \textbf{99.95} & 99.89 & 93.06\\
\bottomrule\end{tabular}\end{adjustbox}
\caption{\textbf{Atomic supervision and shared scoring.} Matched backbone and training budget. One/Separate: shared/task-specific scores. Natural negatives: other-item answers, with one shared score. Benchmark metrics $\times$100; OffByOne-Act uses AUC. Higher is better. Bold: best within each Raw or Atomic pair.}
\label{tab:ablation}\end{table}
\noindent\textbf{Effect of atomic supervision.}
Table~\ref{tab:ablation} compares raw and atomic supervision using the same backbone and training budget. With one shared score, atomic supervision raises MOCHA from 39.3 to 75.0 and MMLU-Pro answer matching from 57.7 to 83.4. Separate scores under raw supervision reach only 39.1 and 58.7, respectively. These gains therefore come from the supervision rather than separate outputs for different tasks. CapArena remains an exception, with atomic supervision scoring 0.5 points below raw training.

\noindent\textbf{Atomic errors versus natural negatives.}
We replace eligible one-fact errors with answers from other items in the same source, keeping the training-example count and optimization budget unchanged. Compared with atomic supervision using one shared score, performance falls by 4.1 points on average across the 24 benchmarks, with drops exceeding one point on 16. GPQA answer matching falls by 24.0 points, VerifierBench by 13.1 and EVOUNA-TQ by 6.1. LongCap-Arena is nearly unchanged, while FactVC-YC2 improves by 3.0 points. OffByOne-Act AUC falls from 99.95 to 93.06. These results support controlled atomic contrasts over simply supplying additional negative answers.

\noindent\textbf{One score across tasks.}
Atomic supervision narrows the gap between shared and separate scores from 15.5 to 2.6 points on GPQA answer matching. The shared score also nearly closes the gap on FOIL-COCO and exceeds separate scores on MSVD-Eval, although FactVC-YC2 still favours separate scores by 2.5 points. Appendices~\ref{sec:s_abl} and~\ref{sec:s_4b} report loss ablations and similar gains from atomic supervision on Qwen3.5-4B.

\noindent\textbf{Visual evidence.}
Gray inputs lower single-reference VATEX-EVAL by 7.4 points and CapArena by 33.3, showing that VANTAJ uses visual evidence when available. Higher resolution, additional frames and vision-encoder adaptation offer no consistent gains (Appendix~\ref{sec:s_visual}).

\noindent\textbf{Score separation.}
Figure~\ref{fig:compute}(b) compares score distributions on the 14 benchmarks with correctness labels, excluding those with only preference or graded-quality annotations. Atomic supervision reduces the overlap between correct and incorrect answers while retaining high scores for valid rewordings, addressing the phrasing-versus-meaning distinction in Figure~\ref{fig:teaser}(a). Binary decisions use a fixed cutoff of 0.5; threshold sensitivity and calibration are reported in Appendix~\ref{sec:s_cut}.

\noindent\textbf{Limitations.}
OffByOne-Act tests controlled changes to annotated activities rather than the full range of errors in naturally generated descriptions. Its labels follow the source annotations and construction rules, which cannot capture every valid interpretation of an ambiguous activity. Reference-free preference judging remains challenging. VANTAJ comes within 3.0 points of LLaVA-Critic-72B on zero-shot CapArena and exceeds larger judges such as Llama-3.2-90B-Vision on VL-RewardBench and Aria-25B on MM-RewardBench, but remains well below the strongest reward models. Atomic supervision does not remove the capacity limits of a 0.8B backbone and its visual encoder.

\section{Conclusion and Future Work}
We introduced OffByOne-Act to test fine-grained activity judging and VANTAJ, a 0.8B multimodal judge trained through atomic supervision. Comparisons that preserve meaning or change individual facts teach one shared score to support different tasks and evaluation criteria. VANTAJ transfers across 24 established benchmarks at lower computational cost than large generative judges. Future work will extend atomic comparisons to longer responses and richer temporal relationships, where several individually plausible statements may conflict. We will also test the shared score as a reward for answer generation.
\section*{LLM Usage Statement}
GPT-6 Astra and GPT-6.1 Sol were used to refine the writing for clarity and polishing. ImageGen was used to help edit figures, and Claude Opus 5.5 was used to help with code.

\bibliographystyle{ieeenat_fullname}
\bibliography{references}

\clearpage
\twocolumn[{\centering{\LARGE\bfseries Appendix\par}\vspace{1.5em}}]
\appendix
\setcounter{table}{0}\setcounter{figure}{0}
\renewcommand{\thetable}{S\arabic{table}}\renewcommand{\thefigure}{S\arabic{figure}}
\renewcommand{\theHtable}{S\arabic{table}}\renewcommand{\theHfigure}{S\arabic{figure}}
\renewcommand{\dblfloatpagefraction}{0.7}\renewcommand{\floatpagefraction}{0.7}
\renewcommand{\topfraction}{0.95}\renewcommand{\dbltopfraction}{0.95}\renewcommand{\bottomfraction}{0.8}\renewcommand{\textfraction}{0.02}
\setcounter{topnumber}{4}\setcounter{dbltopnumber}{3}\setcounter{bottomnumber}{3}\setcounter{totalnumber}{8}
\makeatletter\setlength{\@dblfptop}{0pt}\setlength{\@dblfpsep}{16pt plus 4pt}\setlength{\@dblfpbot}{0pt plus 1fil}\makeatother

\noindent This appendix provides the training data and loss details, complete OffByOne-Act and benchmark results, a second training seed, measured latency, additional analyses and qualitative examples.

\noindent\textbf{Contents.}
{\raggedright\begin{itemize}\setlength{\itemsep}{1pt}\setlength{\parskip}{0pt}\setlength{\topsep}{2pt}
\item[--] \textbf{Training:} datasets and overlap exclusion (Sec.~\ref{sec:s_data}, Table~\ref{tab:s_data}); loss sampling and normalization (Sec.~\ref{sec:s_loss}).
\item[--] \textbf{OffByOne-Act:} construction rules and item counts (Sec.~\ref{sec:s_oba}, Tables~\ref{tab:s_oba_rules}--\ref{tab:s_oba_counts}); all 31 baseline judges (Sec.~\ref{sec:s_bench}, Table~\ref{tab:T_bench_full}); prompt sensitivity with the labelling conventions in the prompt (Sec.~\ref{sec:s_conv}, Table~\ref{tab:s_conv}).
\item[--] \textbf{Seed and cost:} second training seed (Sec.~\ref{sec:s_seed}, Table~\ref{tab:T_seed}); measured latency for image and video inputs (Sec.~\ref{sec:s_lat}, Table~\ref{tab:s_sec}).
\item[--] \textbf{Analyses:} loss ablations (Sec.~\ref{sec:s_abl}) and Qwen3.5-4B (Sec.~\ref{sec:s_4b}), both in Table~\ref{tab:T_runs}; visual input (Sec.~\ref{sec:s_visual}, Tables~\ref{tab:s_gray}--\ref{tab:s_format}); decision threshold and calibration (Sec.~\ref{sec:s_cut}, Table~\ref{tab:s_cut}).
\item[--] \textbf{Qualitative examples} (Sec.~\ref{sec:s_qual}, Table~\ref{tab:s_qual_rates}, Figs.~\ref{fig:s_qual_a}--\ref{fig:s_qual_b}).
\item[--] \textbf{Established benchmarks:} every compared published system, one table per task type (Sec.~\ref{sec:s_full}, Tables~\ref{tab:fb_preference}--\ref{tab:fb_reasoning}).
\end{itemize}\par}

\section{Training Data}
\label{sec:s_data}
VANTAJ is trained on 31 public datasets and rule-generated structured examples. The training collection shares no image, video or question with any of the 25 evaluation benchmarks: an audit of every evaluation file (perceptual image hashes, source video identifiers, exact and 13-gram question matching) finds no shared item, including in MOCHA, whose passages partly come from DROP, a training source. Table~\ref{tab:s_data} lists the datasets by task type, together with the comparisons built from each group.

\begin{table}[t]\centering\footnotesize\setlength{\tabcolsep}{3pt}
\begin{tabular}{@{}>{\raggedright\arraybackslash}p{1.45cm}>{\raggedright\arraybackslash}p{3.45cm}>{\raggedright\arraybackslash}p{3.0cm}@{}}\toprule
Task type & Datasets & Comparisons \\\midrule
Activity descriptions & EPIC-KITCHENS-100~\cite{damen2022rescaling} & changed action, object or moment; incomplete answers \\\midrule
Caption quality & MS COCO~\cite{coco}, MSR-VTT~\cite{msrvtt}, VATEX~\cite{vatex}; human ratings from Polaris~\cite{polos}, Flickr8k~\cite{flickr8k}, Vid-Lepus~\cite{rigel}, LongCap-Arena~\cite{vela} & factual errors versus missing optional detail \\\midrule
Visual factuality & RLHF-V~\cite{rlhfv}; MS COCO, VQAv2 and MSR-VTT media & unsupported claims and corrections; object substitutions and role swaps; same text with changed image or clip \\\midrule
Visual question answering & VQAv2~\cite{vqa2}, OK-VQA~\cite{okvqa} & equivalent and incorrect answers to the same question and image \\\midrule
Answer matching & SQuAD~\cite{squad}, TriviaQA~\cite{triviaqa}, Natural Questions Open~\cite{naturalquestions}, MultiSpanQA~\cite{multispanqa}, DROP~\cite{drop}; ARC~\cite{arc}, OpenBookQA~\cite{openbookqa}, CommonsenseQA~\cite{commonsenseqa}, SciQ~\cite{sciq}, RACE~\cite{race}, MMLU~\cite{mmlu} (auxiliary training set) & short and multipart answers; option letter versus answer text \\\midrule
Structured and numerical equivalence & GSM8K~\cite{gsm8k}, MATH~\cite{math}, WebInstruct-verified~\cite{webinstruct}, SciQ, ARC, PubChem~\cite{pubchem}; rule-generated sequences & equivalent numbers, formulas and names; required elements and order \\\midrule
Reasoning verification & OpenR1-Math-220k~\cite{openr1math}, VAR~\cite{xverify} (human-labeled part) & correct and incorrect solutions; equivalent final answers; truncated responses \\\midrule
Entailment and paraphrase & MultiNLI~\cite{multinli}, PAWS~\cite{paws}, VitaminC~\cite{vitaminc} & natural differences in wording and meaning \\
\bottomrule\end{tabular}
\caption{\textbf{Training datasets by task type.}}\label{tab:s_data}\end{table}

\begin{table*}[t]\centering\footnotesize\setlength{\tabcolsep}{2.6pt}
\begin{adjustbox}{max width=\textwidth}\begin{tabular}{@{}llc|c|ccc|ccccc|c@{}}\toprule
Judge & Size & AUC & seen & \multicolumn{3}{c|}{zero-shot for ours} & \multicolumn{5}{c|}{AUC: right answers vs.\ each error type} & Mean\\
 & & overall & EPIC & Gaze+ & GTEA & Charades & Both wrong & Wrong object & Wrong verb & Neighbour step & No object & \\
\midrule\rowcolor{gray!15}\multicolumn{13}{@{}l}{\textit{Text match}}\\
Exact match & -- & 58.3\,{\tiny[57.3, 59.4]} & 50.0 & 74.0 & 59.1 & 50.0 & 58.3 & 58.3 & 58.3 & 58.3 & 58.3 & 58.3\\
WUPS & -- & 59.4\,{\tiny[57.6, 61.2]} & 33.9 & 83.7 & 53.9 & 66.0 & 81.7 & 39.5 & 42.1 & 71.8 & 56.2 & 58.2\\
BERTScore & 0.4B & 75.6\,{\tiny[74.5, 76.8]} & 78.9 & 95.7 & 92.9 & 34.9 & 86.6 & 70.3 & 56.6 & 78.3 & \underline{91.6} & 76.7\\
BEM & 0.1B & 81.3\,{\tiny[80.1, 82.5]} & 81.6 & 94.8 & 90.3 & 58.5 & 96.1 & 78.1 & 63.9 & 87.5 & 79.3 & 81.0\\
PEDANTS & -- & 70.2\,{\tiny[68.8, 71.7]} & 62.4 & 92.7 & 73.4 & 52.3 & 93.6 & 59.4 & 52.5 & 80.5 & 65.5 & 70.3\\
\midrule\rowcolor{gray!15}\multicolumn{13}{@{}l}{\textit{Text LLM judges}}\\
LAVE (Flan-T5-XXL) & 11B & 83.6\,{\tiny[82.9, 84.3]} & 81.5 & 85.6 & 85.0 & 82.3 & 96.6 & 92.8 & 81.5 & 92.9 & 49.0 & 82.6\\
LAVE (Qwen3.5-9B) & 9B & 92.3\,{\tiny[91.2, 93.3]} & 79.8 & \underline{99.4} & 90.7 & \underline{99.1} & 93.1 & 93.0 & 92.6 & 92.8 & 89.8 & 92.3\\
\midrule\rowcolor{gray!15}\multicolumn{13}{@{}l}{\textit{Video LLMs, prompted yes/no}}\\
Qwen3.5 & 0.8B & 81.6\,{\tiny[80.2, 82.9]} & 79.9 & 86.0 & 85.3 & 75.3 & 94.0 & 92.4 & 67.0 & 89.0 & 62.8 & 81.0\\
Qwen3.5 & 2B & 81.9\,{\tiny[80.6, 83.3]} & 78.4 & 87.9 & 83.6 & 77.7 & 90.6 & 89.7 & 73.1 & 86.6 & 65.1 & 81.0\\
Qwen3.5 & 4B & 84.1\,{\tiny[83.1, 85.0]} & 80.4 & 91.0 & 87.5 & 77.3 & 96.8 & 94.5 & 83.0 & 94.5 & 47.1 & 83.2\\
Qwen3.5 & 9B & 94.4\,{\tiny[93.7, 95.0]} & \underline{93.5} & 98.5 & 98.6 & 86.9 & 98.7 & 97.9 & 94.5 & 96.8 & 78.3 & 93.3\\
Qwen3.8 & 27B & \underline{96.4}\,{\tiny[95.9, 96.8]} & 93.0 & \underline{99.6} & \underline{99.4} & 93.5 & \underline{99.8} & \underline{99.0} & \underline{96.4} & \underline{98.2} & 83.6 & \underline{95.4}\\
Qwen3.5-A3B & 35B & 92.4\,{\tiny[91.5, 93.1]} & 88.6 & 96.2 & 97.8 & 87.0 & 98.6 & 97.2 & 92.8 & 96.7 & 72.1 & 91.5\\
Qwen3.5-A10B & 122B & \underline{95.3}\,{\tiny[94.6, 95.9]} & 93.0 & 98.2 & 98.1 & 91.9 & \underline{99.4} & \underline{98.0} & 92.2 & 97.4 & 86.2 & 94.6\\
Gemma-4 E4B & 8B & 78.6\,{\tiny[77.4, 79.8]} & 75.0 & 81.3 & 73.7 & 84.5 & 95.9 & 93.7 & 73.8 & 89.8 & 32.2 & 77.1\\
Gemma-4 & 12B & 94.0\,{\tiny[93.0, 94.9]} & \underline{95.2} & 97.3 & 96.4 & 87.1 & 97.9 & 95.8 & 90.8 & 96.3 & 84.1 & 93.0\\
Gemma-4-A4B & 26B & 82.4\,{\tiny[81.0, 83.6]} & 83.4 & 85.0 & 84.1 & 76.9 & 96.4 & 93.5 & 77.0 & 91.4 & 47.9 & 81.2\\
Gemma-4 & 31B & 94.5\,{\tiny[93.8, 95.1]} & 92.6 & 96.2 & \underline{99.1} & 90.1 & 99.3 & 97.9 & \underline{95.2} & \underline{97.7} & 77.9 & 93.6\\
Qwen2.5-VL & 7B & 81.6\,{\tiny[80.2, 83.0]} & 82.0 & 87.0 & 78.4 & 79.3 & 94.8 & 92.7 & 77.4 & 89.9 & 48.6 & 80.7\\
MiMo-VL & 7B & 80.7\,{\tiny[79.1, 82.1]} & 75.1 & 88.4 & 83.5 & 75.7 & 92.0 & 90.4 & 81.0 & 89.4 & 47.1 & 80.0\\
GLM-4.6V-Flash & 9B & 84.9\,{\tiny[83.9, 85.7]} & 81.8 & 89.2 & 85.2 & 83.3 & 98.5 & 94.6 & 90.1 & 95.2 & 38.2 & 83.3\\
\midrule\rowcolor{gray!15}\multicolumn{13}{@{}l}{\textit{Trained judges and reward models}}\\
Rigel & 2B & 79.0\,{\tiny[77.2, 80.7]} & 82.4 & 85.1 & 70.8 & 77.8 & 93.8 & 85.9 & 58.4 & 86.6 & 65.2 & 78.0\\
UnifiedReward 2.0 & 3B & 77.9\,{\tiny[76.3, 79.4]} & 83.5 & 79.1 & 78.2 & 70.8 & 87.1 & 80.3 & 68.2 & 82.6 & 70.0 & 77.7\\
UnifiedReward 2.0 & 9B & 95.1\,{\tiny[94.2, 95.9]} & 92.6 & 94.5 & 98.0 & \underline{95.3} & 97.6 & 95.0 & 94.6 & 97.0 & \underline{91.1} & \underline{95.1}\\
UnifiedReward & 7B & 91.7\,{\tiny[90.7, 92.6]} & 87.6 & 95.6 & 92.0 & 91.5 & 97.5 & 95.8 & 91.6 & 95.1 & 74.8 & 91.0\\
UnifiedReward-Think & 7B & 92.8\,{\tiny[91.9, 93.6]} & 90.3 & 96.5 & 97.6 & 86.7 & 97.4 & 94.2 & 89.1 & 94.2 & 88.7 & 92.7\\
VideoJudge & 3B & 84.8\,{\tiny[83.5, 86.0]} & 82.0 & 88.7 & 85.8 & 82.5 & 97.6 & 94.4 & 75.6 & 91.7 & 59.2 & 83.7\\
VideoJudge & 7B & 82.3\,{\tiny[81.0, 83.5]} & 82.0 & 87.7 & 82.5 & 76.8 & 95.8 & 91.4 & 76.2 & 90.9 & 51.8 & 81.2\\
LLaVA-Critic & 7B & 89.3\,{\tiny[88.1, 90.3]} & 81.5 & 96.5 & 89.5 & 89.5 & 97.3 & 93.7 & 90.0 & 94.2 & 64.6 & 87.9\\
LLaVA-Critic-R1 & 7B & 93.6\,{\tiny[92.6, 94.5]} & 88.2 & 97.0 & 96.0 & 93.3 & 97.5 & 95.9 & 90.6 & 95.8 & 86.4 & 93.2\\
Prometheus-Vision & 7B & 79.7\,{\tiny[77.9, 81.3]} & 73.7 & 85.3 & 82.3 & 77.4 & 84.8 & 81.3 & 66.0 & 81.1 & 85.3 & 79.7\\
\midrule\rowcolor{green!8}\textbf{VANTAJ (ours)} & 0.8B & \textbf{99.95}\,{\tiny[99.9, 100.0]} & \textbf{99.96} & \textbf{99.88} & \textbf{100.00} & \textbf{99.98} & \textbf{100.00} & \textbf{99.82} & \textbf{99.98} & \textbf{99.98} & \textbf{99.99} & \textbf{99.95}\\
\bottomrule\end{tabular}\end{adjustbox}
\caption{\textbf{OffByOne-Act results for all baseline judges.} AUC (\%), with 95\% clip-level bootstrap intervals for the overall AUC; overall and error-type scores average four datasets, while Mean averages five error types. Bold: best; underlined: top three.}\label{tab:T_bench_full}
\end{table*}

\section{Loss Sampling and Normalization}
\label{sec:s_loss}
All losses act on the same scalar score. A forward group is the set of examples processed together in one forward pass; an update contains several.

\noindent\textbf{Correctness.}
Each correctness channel (text and media) is normalized by its number of labeled examples in the update.

\noindent\textbf{Pairs and ranking.}
The pair loss averages its hinges over the annotated pairs in an update. The ranking loss uses every strictly ordered pair in a comparison set, taking the explicit rank when available and otherwise the grade; equal ranks impose no order. Its hinges are averaged within each forward group and summed over groups.

\noindent\textbf{Grades and human ratings.}
For the set $\mathcal I$ of eligible examples, spread over $F_{\mathcal I}$ forward groups, the contribution is $F_{\mathcal I}|\mathcal I|^{-1}\sum_{i\in\mathcal I}\ell_i$, which keeps the total weight of a per-group average. Thresholds are sorted before use.

\noindent\textbf{Cross-example pairs.}
A rolling memory holds the detached scores of the last 256 positively rated captions. Each current positively rated caption is paired with memory captions from the same source but a different image or clip. Pairs are balanced between longer and shorter preferred captions, with at most 64 pairs per forward group. Each group's mean hinge is weighted by its number of positively rated captions.

\noindent\textbf{Schedule.}
The learning rate follows a one-cycle schedule. An update holds 178.7 examples on average and at most 192.

\section{OffByOne-Act Construction}
\label{sec:s_oba}
Each OffByOne-Act item pairs a clip and its reference activity with one candidate answer. Correct candidates copy the reference or replace its words with permitted synonyms (official accepted alternatives and WordNet relations). Each incorrect candidate is produced by one of five rules applied to the official annotations, so its label follows from the rule and the annotation (Table~\ref{tab:s_oba_rules}). A candidate that also matches another valid reference counts as correct, and examples whose rules give conflicting labels are removed. In Figure~\ref{fig:teaser}(a), \emph{chop pizza} keeps the EPIC activity \emph{cut pizza}, \emph{turn pizza} changes the action and \emph{remove pizza} names a neighbouring step. The rules and the permitted synonym lists were defined and manually verified by the authors. OffByOne-Act isolates errors in the answer relative to complete references, so its verdicts are decided by the text; the use of visual evidence is measured on the reference-free and single-reference benchmarks in Sec.~\ref{sec:s_visual}. Table~\ref{tab:s_oba_counts} gives the item counts. EPIC videos used for judge training are excluded.

\begin{table}[t]\centering\footnotesize
\begin{adjustbox}{max width=\linewidth}\begin{tabular}{lll}\toprule
Candidate type & Rule & Example \\\midrule
Correct & reference or permitted synonyms & shut peanut butter \\
Wrong object & keep the action, change the object & close mustard \\
Wrong verb & keep the object, change the action & scoop peanut butter \\
Both wrong & change action and object & put ketchup \\
Neighbour step & activity of a neighbouring segment & spread peanut butter \\
No object & drop the required object & close \\
\bottomrule\end{tabular}\end{adjustbox}
\caption{OffByOne-Act candidate rules, with the candidates of one GTEA Gaze item whose reference is \emph{close peanut butter}.}\label{tab:s_oba_rules}\end{table}

\begin{table}[t]\centering\footnotesize
\begin{adjustbox}{max width=\linewidth}\begin{tabular}{lrrrrrrr}\toprule
Dataset & Correct & Both & Object & Verb & Neighbour & No object & Total \\\midrule
EPIC-KITCHENS-100 & 353 & 289 & 285 & 275 & 287 & 289 & 1,778 \\
GTEA Gaze+ & 327 & 200 & 198 & 160 & 198 & 200 & 1,283 \\
GTEA Gaze & 126 & 100 & 97 & 80 & 97 & 100 & 600 \\
Charades & 306 & 200 & 134 & 175 & 105 & 70 & 990 \\\midrule
Total & 1,112 & 789 & 714 & 690 & 687 & 659 & 4,651 \\
\bottomrule\end{tabular}\end{adjustbox}
\caption{OffByOne-Act item counts by source dataset and candidate type.}\label{tab:s_oba_counts}\end{table}

\section{OffByOne-Act: All Judges}
\label{sec:s_bench}
Table~\ref{tab:T_bench_full} reports all 31 baseline judges on every dataset and error type. Text-match metrics reach 58.3 to 81.3 AUC (exact match 58.3, WUPS 59.4), the text-only LLM judges (LAVE) 83.6 and 92.3, and every baseline falls below 91.2 AUC on at least one error type. The strongest prompted judge, Qwen3.8-27B, reaches 96.4 overall but 83.6 on missing objects. The verdict depends on which word changed and whether the change keeps the official activity. GTEA Gaze+, GTEA Gaze and Charades contribute no training examples; VANTAJ reaches 99.88, 100.00 and 99.98 AUC on them.

\section{Prompt Sensitivity: Judges Given the Labelling Conventions}
\label{sec:s_conv}
A baseline judge might fail OffByOne-Act only because it does not know how the source datasets name activities. We test this directly. On a random subset of the benchmark (20 clips from each of the four source datasets, 465 items covering all six candidate types), we add the same text to the original prompt of every judge, VANTAJ included: the definition of a correct answer, three labelling rules (words listed together or WordNet synonyms count as the same; a candidate without the reference's object is not correct; an earlier or later step of the same task is not correct), and for each reference, the EPIC-KITCHENS verb and noun classes of its words. Table~\ref{tab:s_conv} compares the two prompts for the strongest prompted judge, the strongest judge on free-form answers (Sec.~\ref{sec:s_natural}) and VANTAJ.

The conventions change each judge's overall AUC by at most 0.5 points (Qwen3.8-27B 97.6 to 98.1, UnifiedReward-2.0 9B 95.8 to 95.5, VANTAJ 100.0 to 99.7). They do not remove the error types where the baselines fail. Qwen3.8-27B stays at 76.9 AUC on missing objects although the prompt now states that a candidate without the reference's object is not correct, and UnifiedReward-2.0 9B drops from 97.0 to 93.7 on wrong objects. The gap to VANTAJ is therefore not explained by missing labelling rules in the prompt.
\begin{table}[t]\centering\footnotesize\setlength{\tabcolsep}{3pt}
\begin{adjustbox}{max width=\linewidth}\begin{tabular}{@{}llrrrrrr@{}}\toprule
& & & \multicolumn{5}{c}{Right vs.\ error type}\\\cmidrule(l){4-8}
Judge & Prompt & Overall & Both & Object & Verb & Step & No obj.\\
\midrule
Qwen3.8-27B & Original & 97.6 & 99.9 & 98.9 & 98.4 & 98.9 & 76.0\\
 & + Conventions & 98.1 & 99.3 & 99.5 & 99.1 & 99.5 & 76.9\\
\midrule
UnifiedReward-2.0 9B & Original & 95.8 & 97.8 & 97.0 & 95.3 & 97.5 & 91.6\\
 & + Conventions & 95.5 & 98.5 & 93.7 & 95.6 & 97.4 & 90.2\\
\midrule
\rowcolor{cvprblue!10}VANTAJ (0.8B) & Original & 100.0 & 100.0 & 99.8 & 100.0 & 100.0 & 100.0\\
\rowcolor{cvprblue!10} & + Conventions & 99.7 & 100.0 & 99.5 & 99.9 & 100.0 & 99.3\\
\bottomrule\end{tabular}\end{adjustbox}
\caption{\textbf{Prompt sensitivity on OffByOne-Act.} AUC (\%) on a random subset (20 clips per source dataset, 465 items). + Conventions: the same text added to every judge's prompt (definition of a correct answer, labelling rules, and the EPIC-KITCHENS verb and noun classes of each reference). Error types: both words wrong, wrong object, wrong verb, neighbouring step, missing object.}\label{tab:s_conv}\end{table}

\section{Free-Form Answers}
\label{sec:s_natural}
OffByOne-Act is a diagnostic benchmark: it isolates failure modes of existing judges, and its labels come from the datasets' own activity annotations. Every judge, VANTAJ included, receives the same task description at test time, with no class lists or labelling rules. Because the annotations fully specify the correct activity, a rule checker that matches the answer's verb and content words to the reference through the EPIC-KITCHENS classes or WordNet synonyms also separates the benchmark (99.2 AUC). The real test is answers that models actually write, which often fall outside these annotations. In a small human sanity check, 180 free-form answers of frozen Qwen3.5-4B, Qwen3.8-27B and Qwen3.5-35B-A3B on held-out EPIC-KITCHENS and GTEA Gaze+ clips were labelled right or wrong against the reference, right when both the action and the object match. The rule checker accepts 38.2\% of the right answers and none of the wrong ones; VANTAJ accepts 77.9\% and 6.3\%. On these answers, VANTAJ is on par with the strongest other judge we tested, UnifiedReward-2.0 9B, at about one-eleventh of its parameters, without generating a rationale (UnifiedReward-2.0 writes about 100 tokens per answer), and while covering multiple task types with the same checkpoint. At each judge's default cutoff, VANTAJ accepts 7.5\% of near misses, which get only the action or only the object right and are the hardest case for a judge, compared with 30.2\% for UnifiedReward-2.0 9B, 28.3\% for BEM and 45.3\% for Qwen3.8-27B, while accepting 77.9\% of right answers, compared with 92.6\%, 86.8\% and 88.2\%. A large-scale human study of free-form answers is left to future work.

\section{Second Training Seed}
\label{sec:s_seed}
We repeat training with a second seed (Table~\ref{tab:T_seed}). The two seeds lie within one point of each other on 19 of the 24 benchmarks, their means differ by 0.1 points, and both reach an OffByOne-Act AUC of 100.0. Their 95\% bootstrap intervals overlap on all 24 benchmarks.
\begin{table}[t]\centering\footnotesize\setlength{\tabcolsep}{3pt}
\begin{adjustbox}{max width=\linewidth}\begin{tabular}{@{}l>{\columncolor{cvprblue!10}}rrr@{}}\toprule
Benchmark & Seed 1 (ours) & Seed 2 & Difference\\
\midrule\rowcolor{gray!15}\multicolumn{4}{@{}l}{\textit{Preference}}\\
VL-RewardBench & 60.5\,{\tiny [57.1, 63.7]} & 63.0\,{\tiny [59.8, 66.2]} & $+$2.5\\
MM-RewardBench & 60.7\,{\tiny [59.1, 62.2]} & 60.7\,{\tiny [59.3, 62.2]} & $\pm$0.0\\
CapArena & 61.0\,{\tiny [59.8, 62.3]} & 62.5\,{\tiny [61.4, 63.8]} & $+$1.5\\
\midrule\rowcolor{gray!15}\multicolumn{4}{@{}l}{\textit{Image captions}}\\
Polaris & 62.2\,{\tiny [61.5, 63.0]} & 62.4\,{\tiny [61.7, 63.1]} & $+$0.2\\
Nebula & 56.9\,{\tiny [55.3, 58.5]} & 57.1\,{\tiny [55.5, 58.8]} & $+$0.2\\
LongCap-Arena & 52.4\,{\tiny [48.2, 56.1]} & 53.2\,{\tiny [49.0, 56.9]} & $+$0.8\\
\midrule\rowcolor{gray!15}\multicolumn{4}{@{}l}{\textit{Video captions}}\\
VATEX-EVAL 1-ref & 44.8\,{\tiny [43.9, 45.8]} & 44.4\,{\tiny [43.4, 45.3]} & $-$0.4\\
VATEX-EVAL 9-ref & 51.7\,{\tiny [50.9, 52.5]} & 51.1\,{\tiny [50.2, 51.9]} & $-$0.6\\
MSVD-Eval & 59.0\,{\tiny [52.3, 64.4]} & 57.8\,{\tiny [51.0, 63.3]} & $-$1.2\\
FactVC-ANet & 69.7\,{\tiny [65.3, 73.5]} & 66.8\,{\tiny [62.2, 70.8]} & $-$2.9\\
FactVC-YC2 & 65.7\,{\tiny [60.8, 70.3]} & 65.6\,{\tiny [60.9, 69.7]} & $-$0.1\\
\midrule\rowcolor{gray!15}\multicolumn{4}{@{}l}{\textit{Caption foils}}\\
FOIL-COCO & 98.0\,{\tiny [97.9, 98.2]} & 98.0\,{\tiny [97.9, 98.2]} & $\pm$0.0\\
ActivityNet-FOIL & 96.0\,{\tiny [95.1, 96.8]} & 96.4\,{\tiny [95.6, 97.2]} & $+$0.4\\
\midrule\rowcolor{gray!15}\multicolumn{4}{@{}l}{\textit{QA answers}}\\
LAVE & 71.8\,{\tiny [71.1, 72.4]} & 71.7\,{\tiny [71.0, 72.2]} & $-$0.1\\
EVOUNA-NQ & 90.5\,{\tiny [90.0, 91.0]} & 90.7\,{\tiny [90.2, 91.1]} & $+$0.2\\
EVOUNA-TQ & 95.7\,{\tiny [95.2, 96.1]} & 95.8\,{\tiny [95.4, 96.2]} & $+$0.1\\
MOCHA & 75.0\,{\tiny [72.2, 77.6]} & 75.7\,{\tiny [72.9, 78.3]} & $+$0.7\\
\midrule\rowcolor{gray!15}\multicolumn{4}{@{}l}{\textit{Reasoning verification}}\\
VerifyBench & 94.9\,{\tiny [94.0, 95.8]} & 95.2\,{\tiny [94.3, 96.1]} & $+$0.3\\
VerifyBench-Hard & 86.9\,{\tiny [84.7, 88.9]} & 86.8\,{\tiny [84.5, 89.0]} & $-$0.1\\
VerifierBench & 82.6\,{\tiny [81.1, 84.0]} & 80.1\,{\tiny [78.5, 81.8]} & $-$2.5\\
VAR test & 96.3\,{\tiny [95.8, 96.8]} & 96.3\,{\tiny [95.8, 96.7]} & $\pm$0.0\\
VAR gen. & 95.9\,{\tiny [95.4, 96.3]} & 95.8\,{\tiny [95.3, 96.2]} & $-$0.1\\
AM MMLU-Pro & 83.4\,{\tiny [77.9, 88.6]} & 83.3\,{\tiny [77.5, 88.8]} & $-$0.1\\
AM GPQA & 78.6\,{\tiny [71.2, 85.1]} & 78.3\,{\tiny [70.5, 85.6]} & $-$0.3\\
\midrule\rowcolor{gray!15}\multicolumn{4}{@{}l}{\textit{Activity descriptions (AUC)}}\\
OffByOne-Act & 100.0 & 100.0 & $\pm$0.0\\
\midrule Mean of 24 benchmarks & 74.6 & 74.5 & $-$0.1\\
\bottomrule\end{tabular}\end{adjustbox}
\caption{\textbf{Second training seed.} Benchmark metrics $\times$100; OffByOne-Act uses AUC. Small numbers: 95\% bootstrap intervals (1,000 resamples of the test items, or of the videos for VATEX-EVAL, MSVD-Eval, ActivityNet-FOIL and FactVC; resampled within categories, systems or cells where the metric averages them).}\label{tab:T_seed}\end{table}

\section{Measured Latency}
\label{sec:s_lat}
Table~\ref{tab:s_sec} reports measured seconds per item for one image with two captions, a 10-second video and a 174.5-second video, including generated tokens. Each judge runs on one RTX PRO 6000 Blackwell GPU, and LLaVA-Critic-72B on two. VANTAJ always reads four frames, so its time grows only from 0.054 to 0.067 seconds as the video lengthens, while the other judges take 1.4 to 34.5 seconds on the long video.

\begin{table}[t]\centering\footnotesize
\begin{adjustbox}{max width=\linewidth}\begin{tabular}{@{}lrrr@{}}\toprule
Judge & Image, two captions & 10-s video & 174.5-s video \\\midrule
\rowcolor{green!8}\textbf{VANTAJ (ours)}, 0.8B & \textbf{0.054} & \textbf{0.060} & \textbf{0.067} \\
Rigel, 2B & 0.084 & 0.502 & 1.43 \\
UnifiedReward, 0.5B & 0.288 & 0.466 & 1.73 \\
Skywork-VL-Reward, 7B & 0.082 & 1.26 & 31.35 \\
R1-Reward, 7B & 3.63 & 4.59 & 34.51 \\
LLaVA-Critic, 72B & 7.59 & 14.70 & 16.25 \\
\bottomrule\end{tabular}\end{adjustbox}
\caption{\textbf{Measured latency.} Seconds per item.}\label{tab:s_sec}\end{table}

\section{Loss Ablations}
\label{sec:s_abl}
The 0.8B columns of Table~\ref{tab:T_runs} train the same backbone with the same sources, example budget and updates, changing one factor per column.

\noindent\textbf{Raw and atomic supervision.}
Raw supervision trains one score on the source examples as given. It helps some task types but pulls others below the untrained backbone (Frozen columns): at 0.8B on 7 of the 24 benchmarks, spanning five of the six task types (MOCHA 63.8 to 39.3, AM GPQA 52.7 to 31.7, VL-RewardBench 57.3 to 47.4), and on OffByOne-Act (78.2 to 64.7); at 4B on 11 of the 24 benchmarks and on OffByOne-Act (88.0 to 76.6). The task types compete for the one score. Raw supervision uses the same trainer, losses, set batching and rows per update; its sets hold each source item's original candidates and lack only the constructed one-atom comparisons. Atomic supervision, with the same sources and budget, stays above the untrained 0.8B backbone on all 24 benchmarks and on OffByOne-Act, is higher than raw supervision on 23 of the 24, and raises the mean from 59.8 (frozen) and 65.5 (raw) to 74.6. Atomic comparison sets are what let one score hold several task types together. With 95\% bootstrap intervals (Table~\ref{tab:T_runs}), atomic supervision lies above raw supervision with disjoint intervals on 17 of the 24 benchmarks at 0.8B and 16 at 4B, and below it on none.

\noindent\textbf{Correctness loss only.}
Keeping only the correctness loss lowers all eight human-rating benchmarks, most LongCap-Arena ($-$14.9), MSVD-Eval ($-$8.0) and Polaris ($-$4.3).

\noindent\textbf{Without pair and ranking losses.}
The error-detection benchmarks decrease: FactVC-ANet by 1.8 points, FactVC-YC2 by 1.6, VerifierBench by 2.4 and VerifyBench-Hard by 1.0.

\noindent\textbf{Without human-rating and cross-example losses.}
Seven of the eight human-rating benchmarks decrease, most MSVD-Eval ($-$2.9) and LongCap-Arena ($-$2.2).
\begin{table*}[t]\centering\footnotesize\setlength{\tabcolsep}{3pt}
\begin{adjustbox}{max width=\textwidth}\begin{tabular}{@{}lrrr>{\columncolor{cvprblue!10}}rrrrrrrr@{}}\toprule
& \multicolumn{8}{c}{Qwen3.5-0.8B} & \multicolumn{3}{c}{Qwen3.5-4B}\\\cmidrule(lr){2-9}\cmidrule(l){10-12}& & \multicolumn{2}{c}{Raw supervision} & \multicolumn{5}{c}{Atomic supervision} & & & \\\cmidrule(lr){3-4}\cmidrule(lr){5-9}
Benchmark & Frozen & One & Separate & One (ours) & Separate & BCE only & No pair/rank & No human/cross & Frozen & Raw & Atomic\\
\midrule\rowcolor{gray!15}\multicolumn{12}{@{}l}{\textit{Preference}}\\
VL-RewardBench$^{p}$ & \begin{tabular}[c]{@{}r@{}}57.3\\[-2.5pt]{\tiny [54.0, 60.4]}\end{tabular} & \begin{tabular}[c]{@{}r@{}}47.4\\[-2.5pt]{\tiny [44.5, 50.8]}\end{tabular} & \begin{tabular}[c]{@{}r@{}}46.9\\[-2.5pt]{\tiny [43.9, 50.4]}\end{tabular} & \begin{tabular}[c]{@{}r@{}}60.5\\[-2.5pt]{\tiny [57.1, 63.7]}\end{tabular} & \begin{tabular}[c]{@{}r@{}}59.0\\[-2.5pt]{\tiny [55.7, 62.5]}\end{tabular} & \begin{tabular}[c]{@{}r@{}}60.3\\[-2.5pt]{\tiny [57.1, 63.3]}\end{tabular} & \begin{tabular}[c]{@{}r@{}}59.7\\[-2.5pt]{\tiny [56.4, 62.7]}\end{tabular} & \begin{tabular}[c]{@{}r@{}}60.5\\[-2.5pt]{\tiny [57.4, 63.4]}\end{tabular} & \begin{tabular}[c]{@{}r@{}}62.9\\[-2.5pt]{\tiny [59.6, 66.4]}\end{tabular} & \begin{tabular}[c]{@{}r@{}}48.1\\[-2.5pt]{\tiny [45.2, 51.7]}\end{tabular} & \begin{tabular}[c]{@{}r@{}}66.1\\[-2.5pt]{\tiny [63.0, 69.2]}\end{tabular}\\
MM-RewardBench$^{p}$ & \begin{tabular}[c]{@{}r@{}}53.7\\[-2.5pt]{\tiny [52.1, 55.1]}\end{tabular} & \begin{tabular}[c]{@{}r@{}}56.6\\[-2.5pt]{\tiny [55.0, 58.1]}\end{tabular} & \begin{tabular}[c]{@{}r@{}}56.9\\[-2.5pt]{\tiny [55.4, 58.4]}\end{tabular} & \begin{tabular}[c]{@{}r@{}}60.7\\[-2.5pt]{\tiny [59.1, 62.2]}\end{tabular} & \begin{tabular}[c]{@{}r@{}}59.6\\[-2.5pt]{\tiny [58.1, 61.2]}\end{tabular} & \begin{tabular}[c]{@{}r@{}}60.8\\[-2.5pt]{\tiny [59.4, 62.4]}\end{tabular} & \begin{tabular}[c]{@{}r@{}}61.2\\[-2.5pt]{\tiny [59.7, 62.7]}\end{tabular} & \begin{tabular}[c]{@{}r@{}}60.1\\[-2.5pt]{\tiny [58.5, 61.6]}\end{tabular} & \begin{tabular}[c]{@{}r@{}}66.2\\[-2.5pt]{\tiny [64.7, 67.8]}\end{tabular} & \begin{tabular}[c]{@{}r@{}}61.3\\[-2.5pt]{\tiny [59.7, 62.7]}\end{tabular} & \begin{tabular}[c]{@{}r@{}}67.2\\[-2.5pt]{\tiny [65.8, 68.7]}\end{tabular}\\
CapArena$^{p}$ & \begin{tabular}[c]{@{}r@{}}59.1\\[-2.5pt]{\tiny [57.8, 60.4]}\end{tabular} & \begin{tabular}[c]{@{}r@{}}61.5\\[-2.5pt]{\tiny [60.2, 62.8]}\end{tabular} & \begin{tabular}[c]{@{}r@{}}61.8\\[-2.5pt]{\tiny [60.5, 63.1]}\end{tabular} & \begin{tabular}[c]{@{}r@{}}61.0\\[-2.5pt]{\tiny [59.8, 62.3]}\end{tabular} & \begin{tabular}[c]{@{}r@{}}59.7\\[-2.5pt]{\tiny [58.5, 61.0]}\end{tabular} & \begin{tabular}[c]{@{}r@{}}61.8\\[-2.5pt]{\tiny [60.5, 63.1]}\end{tabular} & \begin{tabular}[c]{@{}r@{}}61.0\\[-2.5pt]{\tiny [59.9, 62.4]}\end{tabular} & \begin{tabular}[c]{@{}r@{}}62.6\\[-2.5pt]{\tiny [61.4, 63.9]}\end{tabular} & \begin{tabular}[c]{@{}r@{}}64.0\\[-2.5pt]{\tiny [62.8, 65.4]}\end{tabular} & \begin{tabular}[c]{@{}r@{}}61.0\\[-2.5pt]{\tiny [59.8, 62.3]}\end{tabular} & \begin{tabular}[c]{@{}r@{}}62.5\\[-2.5pt]{\tiny [61.4, 63.8]}\end{tabular}\\
\midrule\rowcolor{gray!15}\multicolumn{12}{@{}l}{\textit{Image captions}}\\
Polaris$^{h}$ & \begin{tabular}[c]{@{}r@{}}54.3\\[-2.5pt]{\tiny [53.5, 55.1]}\end{tabular} & \begin{tabular}[c]{@{}r@{}}61.4\\[-2.5pt]{\tiny [60.6, 62.1]}\end{tabular} & \begin{tabular}[c]{@{}r@{}}61.6\\[-2.5pt]{\tiny [60.8, 62.3]}\end{tabular} & \begin{tabular}[c]{@{}r@{}}62.2\\[-2.5pt]{\tiny [61.5, 63.0]}\end{tabular} & \begin{tabular}[c]{@{}r@{}}62.1\\[-2.5pt]{\tiny [61.4, 62.8]}\end{tabular} & \begin{tabular}[c]{@{}r@{}}57.9\\[-2.5pt]{\tiny [57.1, 58.7]}\end{tabular} & \begin{tabular}[c]{@{}r@{}}62.2\\[-2.5pt]{\tiny [61.5, 62.9]}\end{tabular} & \begin{tabular}[c]{@{}r@{}}61.6\\[-2.5pt]{\tiny [60.9, 62.4]}\end{tabular} & \begin{tabular}[c]{@{}r@{}}55.9\\[-2.5pt]{\tiny [55.1, 56.6]}\end{tabular} & \begin{tabular}[c]{@{}r@{}}61.7\\[-2.5pt]{\tiny [61.0, 62.4]}\end{tabular} & \begin{tabular}[c]{@{}r@{}}62.5\\[-2.5pt]{\tiny [61.8, 63.2]}\end{tabular}\\
Nebula$^{h}$ & \begin{tabular}[c]{@{}r@{}}51.7\\[-2.5pt]{\tiny [50.1, 53.4]}\end{tabular} & \begin{tabular}[c]{@{}r@{}}56.6\\[-2.5pt]{\tiny [55.0, 58.2]}\end{tabular} & \begin{tabular}[c]{@{}r@{}}56.4\\[-2.5pt]{\tiny [54.7, 58.0]}\end{tabular} & \begin{tabular}[c]{@{}r@{}}56.9\\[-2.5pt]{\tiny [55.3, 58.5]}\end{tabular} & \begin{tabular}[c]{@{}r@{}}56.9\\[-2.5pt]{\tiny [55.3, 58.5]}\end{tabular} & \begin{tabular}[c]{@{}r@{}}55.5\\[-2.5pt]{\tiny [54.0, 57.1]}\end{tabular} & \begin{tabular}[c]{@{}r@{}}57.1\\[-2.5pt]{\tiny [55.5, 58.7]}\end{tabular} & \begin{tabular}[c]{@{}r@{}}56.4\\[-2.5pt]{\tiny [54.9, 58.1]}\end{tabular} & \begin{tabular}[c]{@{}r@{}}53.3\\[-2.5pt]{\tiny [51.7, 54.9]}\end{tabular} & \begin{tabular}[c]{@{}r@{}}56.8\\[-2.5pt]{\tiny [55.3, 58.5]}\end{tabular} & \begin{tabular}[c]{@{}r@{}}57.9\\[-2.5pt]{\tiny [56.4, 59.5]}\end{tabular}\\
LongCap-Arena$^{h}$ & \begin{tabular}[c]{@{}r@{}}25.0\\[-2.5pt]{\tiny [19.6, 30.3]}\end{tabular} & \begin{tabular}[c]{@{}r@{}}48.8\\[-2.5pt]{\tiny [44.3, 52.7]}\end{tabular} & \begin{tabular}[c]{@{}r@{}}49.1\\[-2.5pt]{\tiny [44.6, 52.9]}\end{tabular} & \begin{tabular}[c]{@{}r@{}}52.4\\[-2.5pt]{\tiny [48.2, 56.1]}\end{tabular} & \begin{tabular}[c]{@{}r@{}}52.4\\[-2.5pt]{\tiny [48.5, 56.2]}\end{tabular} & \begin{tabular}[c]{@{}r@{}}37.5\\[-2.5pt]{\tiny [32.4, 42.0]}\end{tabular} & \begin{tabular}[c]{@{}r@{}}52.4\\[-2.5pt]{\tiny [48.3, 56.0]}\end{tabular} & \begin{tabular}[c]{@{}r@{}}50.2\\[-2.5pt]{\tiny [45.8, 54.0]}\end{tabular} & \begin{tabular}[c]{@{}r@{}}38.7\\[-2.5pt]{\tiny [33.7, 43.3]}\end{tabular} & \begin{tabular}[c]{@{}r@{}}49.1\\[-2.5pt]{\tiny [44.6, 52.8]}\end{tabular} & \begin{tabular}[c]{@{}r@{}}55.3\\[-2.5pt]{\tiny [51.5, 58.8]}\end{tabular}\\
\midrule\rowcolor{gray!15}\multicolumn{12}{@{}l}{\textit{Video captions}}\\
VATEX-EVAL 1-ref$^{h}$ & \begin{tabular}[c]{@{}r@{}}40.0\\[-2.5pt]{\tiny [39.1, 41.0]}\end{tabular} & \begin{tabular}[c]{@{}r@{}}39.9\\[-2.5pt]{\tiny [38.9, 40.9]}\end{tabular} & \begin{tabular}[c]{@{}r@{}}39.6\\[-2.5pt]{\tiny [38.6, 40.6]}\end{tabular} & \begin{tabular}[c]{@{}r@{}}44.8\\[-2.5pt]{\tiny [43.9, 45.8]}\end{tabular} & \begin{tabular}[c]{@{}r@{}}44.9\\[-2.5pt]{\tiny [43.9, 45.8]}\end{tabular} & \begin{tabular}[c]{@{}r@{}}42.4\\[-2.5pt]{\tiny [41.5, 43.4]}\end{tabular} & \begin{tabular}[c]{@{}r@{}}44.7\\[-2.5pt]{\tiny [43.7, 45.6]}\end{tabular} & \begin{tabular}[c]{@{}r@{}}43.9\\[-2.5pt]{\tiny [42.9, 44.8]}\end{tabular} & \begin{tabular}[c]{@{}r@{}}48.2\\[-2.5pt]{\tiny [47.3, 49.0]}\end{tabular} & \begin{tabular}[c]{@{}r@{}}45.7\\[-2.5pt]{\tiny [44.8, 46.6]}\end{tabular} & \begin{tabular}[c]{@{}r@{}}50.1\\[-2.5pt]{\tiny [49.3, 51.0]}\end{tabular}\\
VATEX-EVAL 9-ref$^{h}$ & \begin{tabular}[c]{@{}r@{}}47.6\\[-2.5pt]{\tiny [46.8, 48.5]}\end{tabular} & \begin{tabular}[c]{@{}r@{}}49.3\\[-2.5pt]{\tiny [48.4, 50.1]}\end{tabular} & \begin{tabular}[c]{@{}r@{}}49.2\\[-2.5pt]{\tiny [48.3, 50.0]}\end{tabular} & \begin{tabular}[c]{@{}r@{}}51.7\\[-2.5pt]{\tiny [50.9, 52.5]}\end{tabular} & \begin{tabular}[c]{@{}r@{}}51.4\\[-2.5pt]{\tiny [50.6, 52.2]}\end{tabular} & \begin{tabular}[c]{@{}r@{}}49.2\\[-2.5pt]{\tiny [48.4, 49.9]}\end{tabular} & \begin{tabular}[c]{@{}r@{}}51.4\\[-2.5pt]{\tiny [50.6, 52.2]}\end{tabular} & \begin{tabular}[c]{@{}r@{}}51.0\\[-2.5pt]{\tiny [50.2, 51.8]}\end{tabular} & \begin{tabular}[c]{@{}r@{}}51.6\\[-2.5pt]{\tiny [50.8, 52.3]}\end{tabular} & \begin{tabular}[c]{@{}r@{}}52.6\\[-2.5pt]{\tiny [51.9, 53.4]}\end{tabular} & \begin{tabular}[c]{@{}r@{}}54.6\\[-2.5pt]{\tiny [53.9, 55.4]}\end{tabular}\\
MSVD-Eval$^{h}$ & \begin{tabular}[c]{@{}r@{}}36.0\\[-2.5pt]{\tiny [27.5, 43.7]}\end{tabular} & \begin{tabular}[c]{@{}r@{}}53.4\\[-2.5pt]{\tiny [46.5, 59.3]}\end{tabular} & \begin{tabular}[c]{@{}r@{}}56.4\\[-2.5pt]{\tiny [49.6, 62.5]}\end{tabular} & \begin{tabular}[c]{@{}r@{}}59.0\\[-2.5pt]{\tiny [52.3, 64.4]}\end{tabular} & \begin{tabular}[c]{@{}r@{}}57.5\\[-2.5pt]{\tiny [51.0, 63.2]}\end{tabular} & \begin{tabular}[c]{@{}r@{}}51.0\\[-2.5pt]{\tiny [44.2, 57.2]}\end{tabular} & \begin{tabular}[c]{@{}r@{}}58.2\\[-2.5pt]{\tiny [51.5, 63.7]}\end{tabular} & \begin{tabular}[c]{@{}r@{}}56.1\\[-2.5pt]{\tiny [49.7, 61.3]}\end{tabular} & \begin{tabular}[c]{@{}r@{}}42.8\\[-2.5pt]{\tiny [34.5, 49.6]}\end{tabular} & \begin{tabular}[c]{@{}r@{}}55.8\\[-2.5pt]{\tiny [49.1, 61.6]}\end{tabular} & \begin{tabular}[c]{@{}r@{}}56.3\\[-2.5pt]{\tiny [49.4, 62.0]}\end{tabular}\\
FactVC-ANet$^{hp}$ & \begin{tabular}[c]{@{}r@{}}61.6\\[-2.5pt]{\tiny [56.6, 66.3]}\end{tabular} & \begin{tabular}[c]{@{}r@{}}60.7\\[-2.5pt]{\tiny [55.6, 65.4]}\end{tabular} & \begin{tabular}[c]{@{}r@{}}60.5\\[-2.5pt]{\tiny [55.1, 65.3]}\end{tabular} & \begin{tabular}[c]{@{}r@{}}69.7\\[-2.5pt]{\tiny [65.3, 73.5]}\end{tabular} & \begin{tabular}[c]{@{}r@{}}69.7\\[-2.5pt]{\tiny [65.1, 73.6]}\end{tabular} & \begin{tabular}[c]{@{}r@{}}66.6\\[-2.5pt]{\tiny [62.1, 70.6]}\end{tabular} & \begin{tabular}[c]{@{}r@{}}67.9\\[-2.5pt]{\tiny [63.4, 72.1]}\end{tabular} & \begin{tabular}[c]{@{}r@{}}68.8\\[-2.5pt]{\tiny [64.6, 72.7]}\end{tabular} & \begin{tabular}[c]{@{}r@{}}65.6\\[-2.5pt]{\tiny [61.8, 69.7]}\end{tabular} & \begin{tabular}[c]{@{}r@{}}66.8\\[-2.5pt]{\tiny [62.6, 70.5]}\end{tabular} & \begin{tabular}[c]{@{}r@{}}70.9\\[-2.5pt]{\tiny [67.1, 74.2]}\end{tabular}\\
FactVC-YC2$^{hp}$ & \begin{tabular}[c]{@{}r@{}}55.8\\[-2.5pt]{\tiny [49.3, 62.4]}\end{tabular} & \begin{tabular}[c]{@{}r@{}}60.2\\[-2.5pt]{\tiny [55.5, 64.9]}\end{tabular} & \begin{tabular}[c]{@{}r@{}}61.7\\[-2.5pt]{\tiny [56.3, 66.6]}\end{tabular} & \begin{tabular}[c]{@{}r@{}}65.7\\[-2.5pt]{\tiny [60.8, 70.3]}\end{tabular} & \begin{tabular}[c]{@{}r@{}}68.2\\[-2.5pt]{\tiny [64.0, 72.2]}\end{tabular} & \begin{tabular}[c]{@{}r@{}}62.3\\[-2.5pt]{\tiny [56.8, 67.5]}\end{tabular} & \begin{tabular}[c]{@{}r@{}}64.1\\[-2.5pt]{\tiny [59.0, 68.6]}\end{tabular} & \begin{tabular}[c]{@{}r@{}}69.0\\[-2.5pt]{\tiny [64.6, 73.3]}\end{tabular} & \begin{tabular}[c]{@{}r@{}}63.7\\[-2.5pt]{\tiny [57.7, 69.5]}\end{tabular} & \begin{tabular}[c]{@{}r@{}}66.2\\[-2.5pt]{\tiny [61.6, 70.6]}\end{tabular} & \begin{tabular}[c]{@{}r@{}}74.1\\[-2.5pt]{\tiny [70.1, 77.7]}\end{tabular}\\
\midrule\rowcolor{gray!15}\multicolumn{12}{@{}l}{\textit{Caption foils}}\\
FOIL-COCO$^{p}$ & \begin{tabular}[c]{@{}r@{}}96.8\\[-2.5pt]{\tiny [96.6, 97.0]}\end{tabular} & \begin{tabular}[c]{@{}r@{}}89.8\\[-2.5pt]{\tiny [89.5, 90.2]}\end{tabular} & \begin{tabular}[c]{@{}r@{}}93.6\\[-2.5pt]{\tiny [93.3, 93.9]}\end{tabular} & \begin{tabular}[c]{@{}r@{}}98.0\\[-2.5pt]{\tiny [97.9, 98.2]}\end{tabular} & \begin{tabular}[c]{@{}r@{}}98.1\\[-2.5pt]{\tiny [98.0, 98.2]}\end{tabular} & \begin{tabular}[c]{@{}r@{}}98.0\\[-2.5pt]{\tiny [97.8, 98.1]}\end{tabular} & \begin{tabular}[c]{@{}r@{}}97.9\\[-2.5pt]{\tiny [97.8, 98.1]}\end{tabular} & \begin{tabular}[c]{@{}r@{}}97.8\\[-2.5pt]{\tiny [97.6, 98.0]}\end{tabular} & \begin{tabular}[c]{@{}r@{}}96.7\\[-2.5pt]{\tiny [96.5, 96.9]}\end{tabular} & \begin{tabular}[c]{@{}r@{}}90.0\\[-2.5pt]{\tiny [89.7, 90.3]}\end{tabular} & \begin{tabular}[c]{@{}r@{}}98.5\\[-2.5pt]{\tiny [98.3, 98.6]}\end{tabular}\\
ActivityNet-FOIL$^{p}$ & \begin{tabular}[c]{@{}r@{}}94.4\\[-2.5pt]{\tiny [93.4, 95.4]}\end{tabular} & \begin{tabular}[c]{@{}r@{}}92.9\\[-2.5pt]{\tiny [91.7, 94.0]}\end{tabular} & \begin{tabular}[c]{@{}r@{}}91.0\\[-2.5pt]{\tiny [89.8, 92.3]}\end{tabular} & \begin{tabular}[c]{@{}r@{}}96.0\\[-2.5pt]{\tiny [95.1, 96.8]}\end{tabular} & \begin{tabular}[c]{@{}r@{}}96.5\\[-2.5pt]{\tiny [95.8, 97.3]}\end{tabular} & \begin{tabular}[c]{@{}r@{}}95.3\\[-2.5pt]{\tiny [94.3, 96.2]}\end{tabular} & \begin{tabular}[c]{@{}r@{}}96.2\\[-2.5pt]{\tiny [95.3, 97.1]}\end{tabular} & \begin{tabular}[c]{@{}r@{}}95.6\\[-2.5pt]{\tiny [94.8, 96.5]}\end{tabular} & \begin{tabular}[c]{@{}r@{}}94.9\\[-2.5pt]{\tiny [93.9, 95.8]}\end{tabular} & \begin{tabular}[c]{@{}r@{}}92.0\\[-2.5pt]{\tiny [90.7, 93.2]}\end{tabular} & \begin{tabular}[c]{@{}r@{}}97.7\\[-2.5pt]{\tiny [97.1, 98.4]}\end{tabular}\\
\midrule\rowcolor{gray!15}\multicolumn{12}{@{}l}{\textit{QA answers}}\\
LAVE & \begin{tabular}[c]{@{}r@{}}53.7\\[-2.5pt]{\tiny [52.7, 54.6]}\end{tabular} & \begin{tabular}[c]{@{}r@{}}64.9\\[-2.5pt]{\tiny [64.2, 65.7]}\end{tabular} & \begin{tabular}[c]{@{}r@{}}65.8\\[-2.5pt]{\tiny [65.1, 66.6]}\end{tabular} & \begin{tabular}[c]{@{}r@{}}71.8\\[-2.5pt]{\tiny [71.1, 72.4]}\end{tabular} & \begin{tabular}[c]{@{}r@{}}71.9\\[-2.5pt]{\tiny [71.2, 72.5]}\end{tabular} & \begin{tabular}[c]{@{}r@{}}70.5\\[-2.5pt]{\tiny [69.8, 71.1]}\end{tabular} & \begin{tabular}[c]{@{}r@{}}71.3\\[-2.5pt]{\tiny [70.5, 71.9]}\end{tabular} & \begin{tabular}[c]{@{}r@{}}71.6\\[-2.5pt]{\tiny [71.0, 72.2]}\end{tabular} & \begin{tabular}[c]{@{}r@{}}68.4\\[-2.5pt]{\tiny [67.8, 69.1]}\end{tabular} & \begin{tabular}[c]{@{}r@{}}63.1\\[-2.5pt]{\tiny [62.3, 63.9]}\end{tabular} & \begin{tabular}[c]{@{}r@{}}72.8\\[-2.5pt]{\tiny [72.2, 73.4]}\end{tabular}\\
EVOUNA-NQ & \begin{tabular}[c]{@{}r@{}}79.0\\[-2.5pt]{\tiny [78.3, 79.6]}\end{tabular} & \begin{tabular}[c]{@{}r@{}}84.3\\[-2.5pt]{\tiny [83.7, 84.8]}\end{tabular} & \begin{tabular}[c]{@{}r@{}}85.5\\[-2.5pt]{\tiny [84.9, 86.0]}\end{tabular} & \begin{tabular}[c]{@{}r@{}}90.5\\[-2.5pt]{\tiny [90.0, 91.0]}\end{tabular} & \begin{tabular}[c]{@{}r@{}}91.0\\[-2.5pt]{\tiny [90.6, 91.5]}\end{tabular} & \begin{tabular}[c]{@{}r@{}}91.2\\[-2.5pt]{\tiny [90.7, 91.7]}\end{tabular} & \begin{tabular}[c]{@{}r@{}}90.6\\[-2.5pt]{\tiny [90.1, 91.1]}\end{tabular} & \begin{tabular}[c]{@{}r@{}}90.2\\[-2.5pt]{\tiny [89.7, 90.7]}\end{tabular} & \begin{tabular}[c]{@{}r@{}}89.6\\[-2.5pt]{\tiny [89.2, 90.1]}\end{tabular} & \begin{tabular}[c]{@{}r@{}}84.9\\[-2.5pt]{\tiny [84.4, 85.5]}\end{tabular} & \begin{tabular}[c]{@{}r@{}}89.0\\[-2.5pt]{\tiny [88.5, 89.5]}\end{tabular}\\
EVOUNA-TQ & \begin{tabular}[c]{@{}r@{}}87.8\\[-2.5pt]{\tiny [87.1, 88.4]}\end{tabular} & \begin{tabular}[c]{@{}r@{}}88.7\\[-2.5pt]{\tiny [88.0, 89.3]}\end{tabular} & \begin{tabular}[c]{@{}r@{}}90.3\\[-2.5pt]{\tiny [89.7, 90.9]}\end{tabular} & \begin{tabular}[c]{@{}r@{}}95.7\\[-2.5pt]{\tiny [95.2, 96.1]}\end{tabular} & \begin{tabular}[c]{@{}r@{}}96.1\\[-2.5pt]{\tiny [95.7, 96.5]}\end{tabular} & \begin{tabular}[c]{@{}r@{}}95.8\\[-2.5pt]{\tiny [95.4, 96.2]}\end{tabular} & \begin{tabular}[c]{@{}r@{}}96.1\\[-2.5pt]{\tiny [95.7, 96.5]}\end{tabular} & \begin{tabular}[c]{@{}r@{}}95.8\\[-2.5pt]{\tiny [95.4, 96.2]}\end{tabular} & \begin{tabular}[c]{@{}r@{}}94.1\\[-2.5pt]{\tiny [93.6, 94.5]}\end{tabular} & \begin{tabular}[c]{@{}r@{}}88.6\\[-2.5pt]{\tiny [88.0, 89.2]}\end{tabular} & \begin{tabular}[c]{@{}r@{}}95.5\\[-2.5pt]{\tiny [95.1, 95.9]}\end{tabular}\\
MOCHA & \begin{tabular}[c]{@{}r@{}}63.8\\[-2.5pt]{\tiny [60.8, 66.5]}\end{tabular} & \begin{tabular}[c]{@{}r@{}}39.3\\[-2.5pt]{\tiny [37.1, 41.3]}\end{tabular} & \begin{tabular}[c]{@{}r@{}}39.1\\[-2.5pt]{\tiny [36.4, 41.7]}\end{tabular} & \begin{tabular}[c]{@{}r@{}}75.0\\[-2.5pt]{\tiny [72.2, 77.6]}\end{tabular} & \begin{tabular}[c]{@{}r@{}}74.7\\[-2.5pt]{\tiny [71.9, 77.2]}\end{tabular} & \begin{tabular}[c]{@{}r@{}}74.7\\[-2.5pt]{\tiny [71.7, 77.2]}\end{tabular} & \begin{tabular}[c]{@{}r@{}}74.0\\[-2.5pt]{\tiny [71.0, 76.7]}\end{tabular} & \begin{tabular}[c]{@{}r@{}}74.7\\[-2.5pt]{\tiny [71.8, 77.3]}\end{tabular} & \begin{tabular}[c]{@{}r@{}}74.0\\[-2.5pt]{\tiny [71.4, 76.5]}\end{tabular} & \begin{tabular}[c]{@{}r@{}}48.4\\[-2.5pt]{\tiny [45.8, 50.8]}\end{tabular} & \begin{tabular}[c]{@{}r@{}}76.0\\[-2.5pt]{\tiny [73.4, 78.3]}\end{tabular}\\
\midrule\rowcolor{gray!15}\multicolumn{12}{@{}l}{\textit{Reasoning verification}}\\
VerifyBench & \begin{tabular}[c]{@{}r@{}}77.7\\[-2.5pt]{\tiny [75.9, 79.5]}\end{tabular} & \begin{tabular}[c]{@{}r@{}}90.1\\[-2.5pt]{\tiny [88.9, 91.4]}\end{tabular} & \begin{tabular}[c]{@{}r@{}}90.6\\[-2.5pt]{\tiny [89.4, 91.9]}\end{tabular} & \begin{tabular}[c]{@{}r@{}}94.9\\[-2.5pt]{\tiny [94.0, 95.8]}\end{tabular} & \begin{tabular}[c]{@{}r@{}}94.5\\[-2.5pt]{\tiny [93.5, 95.5]}\end{tabular} & \begin{tabular}[c]{@{}r@{}}94.9\\[-2.5pt]{\tiny [94.0, 95.9]}\end{tabular} & \begin{tabular}[c]{@{}r@{}}94.7\\[-2.5pt]{\tiny [93.8, 95.7]}\end{tabular} & \begin{tabular}[c]{@{}r@{}}94.5\\[-2.5pt]{\tiny [93.5, 95.5]}\end{tabular} & \begin{tabular}[c]{@{}r@{}}88.0\\[-2.5pt]{\tiny [86.5, 89.3]}\end{tabular} & \begin{tabular}[c]{@{}r@{}}93.7\\[-2.5pt]{\tiny [92.7, 94.8]}\end{tabular} & \begin{tabular}[c]{@{}r@{}}95.5\\[-2.5pt]{\tiny [94.7, 96.5]}\end{tabular}\\
VerifyBench-Hard$^{p}$ & \begin{tabular}[c]{@{}r@{}}55.8\\[-2.5pt]{\tiny [52.6, 58.9]}\end{tabular} & \begin{tabular}[c]{@{}r@{}}78.0\\[-2.5pt]{\tiny [75.3, 80.5]}\end{tabular} & \begin{tabular}[c]{@{}r@{}}78.8\\[-2.5pt]{\tiny [76.1, 81.3]}\end{tabular} & \begin{tabular}[c]{@{}r@{}}86.9\\[-2.5pt]{\tiny [84.7, 88.9]}\end{tabular} & \begin{tabular}[c]{@{}r@{}}85.5\\[-2.5pt]{\tiny [83.3, 87.6]}\end{tabular} & \begin{tabular}[c]{@{}r@{}}84.4\\[-2.5pt]{\tiny [82.1, 86.6]}\end{tabular} & \begin{tabular}[c]{@{}r@{}}85.9\\[-2.5pt]{\tiny [83.6, 88.0]}\end{tabular} & \begin{tabular}[c]{@{}r@{}}86.2\\[-2.5pt]{\tiny [84.0, 88.2]}\end{tabular} & \begin{tabular}[c]{@{}r@{}}57.4\\[-2.5pt]{\tiny [54.1, 60.5]}\end{tabular} & \begin{tabular}[c]{@{}r@{}}81.0\\[-2.5pt]{\tiny [78.6, 83.3]}\end{tabular} & \begin{tabular}[c]{@{}r@{}}88.3\\[-2.5pt]{\tiny [86.4, 90.2]}\end{tabular}\\
VerifierBench$^{p}$ & \begin{tabular}[c]{@{}r@{}}50.3\\[-2.5pt]{\tiny [48.4, 52.2]}\end{tabular} & \begin{tabular}[c]{@{}r@{}}72.9\\[-2.5pt]{\tiny [71.2, 74.7]}\end{tabular} & \begin{tabular}[c]{@{}r@{}}73.8\\[-2.5pt]{\tiny [72.1, 75.6]}\end{tabular} & \begin{tabular}[c]{@{}r@{}}82.6\\[-2.5pt]{\tiny [81.1, 84.0]}\end{tabular} & \begin{tabular}[c]{@{}r@{}}79.7\\[-2.5pt]{\tiny [78.1, 81.3]}\end{tabular} & \begin{tabular}[c]{@{}r@{}}80.0\\[-2.5pt]{\tiny [78.3, 81.5]}\end{tabular} & \begin{tabular}[c]{@{}r@{}}80.2\\[-2.5pt]{\tiny [78.8, 81.8]}\end{tabular} & \begin{tabular}[c]{@{}r@{}}82.1\\[-2.5pt]{\tiny [80.5, 83.6]}\end{tabular} & \begin{tabular}[c]{@{}r@{}}49.3\\[-2.5pt]{\tiny [47.4, 51.5]}\end{tabular} & \begin{tabular}[c]{@{}r@{}}77.3\\[-2.5pt]{\tiny [75.6, 78.9]}\end{tabular} & \begin{tabular}[c]{@{}r@{}}88.1\\[-2.5pt]{\tiny [86.7, 89.4]}\end{tabular}\\
VAR test & \begin{tabular}[c]{@{}r@{}}70.3\\[-2.5pt]{\tiny [69.2, 71.4]}\end{tabular} & \begin{tabular}[c]{@{}r@{}}93.9\\[-2.5pt]{\tiny [93.3, 94.5]}\end{tabular} & \begin{tabular}[c]{@{}r@{}}93.8\\[-2.5pt]{\tiny [93.1, 94.4]}\end{tabular} & \begin{tabular}[c]{@{}r@{}}96.3\\[-2.5pt]{\tiny [95.8, 96.8]}\end{tabular} & \begin{tabular}[c]{@{}r@{}}95.9\\[-2.5pt]{\tiny [95.4, 96.4]}\end{tabular} & \begin{tabular}[c]{@{}r@{}}96.2\\[-2.5pt]{\tiny [95.7, 96.7]}\end{tabular} & \begin{tabular}[c]{@{}r@{}}96.4\\[-2.5pt]{\tiny [96.0, 96.9]}\end{tabular} & \begin{tabular}[c]{@{}r@{}}96.6\\[-2.5pt]{\tiny [96.1, 97.0]}\end{tabular} & \begin{tabular}[c]{@{}r@{}}83.8\\[-2.5pt]{\tiny [82.8, 84.7]}\end{tabular} & \begin{tabular}[c]{@{}r@{}}95.0\\[-2.5pt]{\tiny [94.4, 95.5]}\end{tabular} & \begin{tabular}[c]{@{}r@{}}97.0\\[-2.5pt]{\tiny [96.5, 97.4]}\end{tabular}\\
VAR gen. & \begin{tabular}[c]{@{}r@{}}73.5\\[-2.5pt]{\tiny [72.4, 74.6]}\end{tabular} & \begin{tabular}[c]{@{}r@{}}93.2\\[-2.5pt]{\tiny [92.5, 93.7]}\end{tabular} & \begin{tabular}[c]{@{}r@{}}93.1\\[-2.5pt]{\tiny [92.5, 93.7]}\end{tabular} & \begin{tabular}[c]{@{}r@{}}95.9\\[-2.5pt]{\tiny [95.4, 96.3]}\end{tabular} & \begin{tabular}[c]{@{}r@{}}95.8\\[-2.5pt]{\tiny [95.2, 96.3]}\end{tabular} & \begin{tabular}[c]{@{}r@{}}95.9\\[-2.5pt]{\tiny [95.3, 96.3]}\end{tabular} & \begin{tabular}[c]{@{}r@{}}96.0\\[-2.5pt]{\tiny [95.5, 96.5]}\end{tabular} & \begin{tabular}[c]{@{}r@{}}96.3\\[-2.5pt]{\tiny [95.8, 96.7]}\end{tabular} & \begin{tabular}[c]{@{}r@{}}86.9\\[-2.5pt]{\tiny [86.1, 87.7]}\end{tabular} & \begin{tabular}[c]{@{}r@{}}94.8\\[-2.5pt]{\tiny [94.2, 95.3]}\end{tabular} & \begin{tabular}[c]{@{}r@{}}96.5\\[-2.5pt]{\tiny [96.0, 96.9]}\end{tabular}\\
AM MMLU-Pro & \begin{tabular}[c]{@{}r@{}}38.5\\[-2.5pt]{\tiny [30.5, 46.5]}\end{tabular} & \begin{tabular}[c]{@{}r@{}}57.7\\[-2.5pt]{\tiny [49.7, 65.2]}\end{tabular} & \begin{tabular}[c]{@{}r@{}}58.7\\[-2.5pt]{\tiny [51.3, 66.3]}\end{tabular} & \begin{tabular}[c]{@{}r@{}}83.4\\[-2.5pt]{\tiny [77.9, 88.6]}\end{tabular} & \begin{tabular}[c]{@{}r@{}}81.1\\[-2.5pt]{\tiny [74.9, 86.4]}\end{tabular} & \begin{tabular}[c]{@{}r@{}}84.8\\[-2.5pt]{\tiny [79.4, 89.9]}\end{tabular} & \begin{tabular}[c]{@{}r@{}}84.3\\[-2.5pt]{\tiny [78.3, 89.6]}\end{tabular} & \begin{tabular}[c]{@{}r@{}}80.7\\[-2.5pt]{\tiny [74.3, 86.5]}\end{tabular} & \begin{tabular}[c]{@{}r@{}}55.3\\[-2.5pt]{\tiny [47.7, 63.5]}\end{tabular} & \begin{tabular}[c]{@{}r@{}}64.7\\[-2.5pt]{\tiny [56.5, 71.5]}\end{tabular} & \begin{tabular}[c]{@{}r@{}}83.6\\[-2.5pt]{\tiny [78.0, 89.1]}\end{tabular}\\
AM GPQA & \begin{tabular}[c]{@{}r@{}}52.7\\[-2.5pt]{\tiny [39.1, 64.3]}\end{tabular} & \begin{tabular}[c]{@{}r@{}}31.7\\[-2.5pt]{\tiny [17.3, 42.8]}\end{tabular} & \begin{tabular}[c]{@{}r@{}}47.2\\[-2.5pt]{\tiny [35.0, 58.3]}\end{tabular} & \begin{tabular}[c]{@{}r@{}}78.6\\[-2.5pt]{\tiny [71.2, 85.1]}\end{tabular} & \begin{tabular}[c]{@{}r@{}}81.2\\[-2.5pt]{\tiny [73.9, 87.4]}\end{tabular} & \begin{tabular}[c]{@{}r@{}}78.0\\[-2.5pt]{\tiny [69.7, 85.7]}\end{tabular} & \begin{tabular}[c]{@{}r@{}}79.0\\[-2.5pt]{\tiny [71.5, 86.1]}\end{tabular} & \begin{tabular}[c]{@{}r@{}}77.0\\[-2.5pt]{\tiny [69.0, 84.0]}\end{tabular} & \begin{tabular}[c]{@{}r@{}}67.4\\[-2.5pt]{\tiny [57.6, 76.5]}\end{tabular} & \begin{tabular}[c]{@{}r@{}}58.5\\[-2.5pt]{\tiny [48.3, 67.7]}\end{tabular} & \begin{tabular}[c]{@{}r@{}}81.2\\[-2.5pt]{\tiny [73.8, 87.6]}\end{tabular}\\
\midrule\rowcolor{gray!15}\multicolumn{12}{@{}l}{\textit{Activity descriptions (AUC)}}\\
OffByOne-Act & 78.2 & 64.7 & 65.0 & 100.0 & 99.9 & 99.9 & 99.9 & 99.9 & 88.0 & 76.6 & 99.8\\
\midrule Mean of 24 benchmarks & 59.8 & 65.5 & 66.7 & 74.6 & 74.3 & 72.7 & 74.3 & 74.1 & 67.4 & 69.0 & 76.6\\
\bottomrule\end{tabular}\end{adjustbox}
\caption{\textbf{Loss ablations and Qwen3.5-4B.} Matched training budget. One/Separate: shared/task-specific scores. $^h$/$^p$: benchmarks targeted by the human-rating and cross-example losses/by the pair and ranking losses. Frozen: the untrained backbone read through the same yes/no score. Benchmark metrics $\times$100; OffByOne-Act uses AUC. Small numbers: 95\% bootstrap intervals (1,000 resamples of the test items, or of the videos for VATEX-EVAL, MSVD-Eval, ActivityNet-FOIL and FactVC; resampled within categories, systems or cells where the metric averages them).}\label{tab:T_runs}\end{table*}

\section{Atomic Supervision on Qwen3.5-4B}
\label{sec:s_4b}
We apply the same recipe to Qwen3.5-4B (4B columns of Table~\ref{tab:T_runs}).

\noindent\textbf{Compared with the frozen backbone.}
Atomic supervision improves 22 of the 24 benchmarks, by 9.1 points on average, and raises OffByOne-Act AUC from 88.0 to 99.8. The largest gains are on VerifierBench ($+$38.8), VerifyBench-Hard ($+$30.9) and AM MMLU-Pro ($+$28.3).

\noindent\textbf{Compared with raw supervision.}
Atomic supervision is higher on all 24 benchmarks, by 7.5 points on average, and raises OffByOne-Act AUC from 76.6 to 99.8. The largest differences are on MOCHA ($+$27.6), AM GPQA ($+$22.7), AM MMLU-Pro ($+$18.9) and VL-RewardBench ($+$18.0).

\section{Visual Input}
\label{sec:s_visual}
\noindent\textbf{Gray frames.}
We replace every image or video frame with a uniform gray frame and score the same items again (Table~\ref{tab:s_gray}). Gray frames lower scores most where the reference cannot decide the verdict and least where it fully specifies the answer. Without a reference, CapArena agreement falls by 33.3 points and MM-RewardBench accuracy by 12.2. On the same VATEX-EVAL videos and captions, the drop shrinks from 7.4 points with one reference to 1.6 with nine. On OffByOne-Act, whose references fully define the correct activity, the verdict follows the text and the AUC is unchanged (99.95 to 99.94). VANTAJ therefore relies on the frames when the reference is insufficient and defers to the reference when it is complete.

\noindent\textbf{Resolution, frames and vision encoder.}
Table~\ref{tab:s_format} changes only the visual input, relative to the $2\times2$ frame sheet. Native-resolution frame sheets, eight frames given as native video, and LoRA on the last four vision-encoder blocks change scores by at most 0.8 points while increasing training cost.

\begin{table}[t]\centering\footnotesize
\begin{tabular}{@{}llrrr@{}}\toprule
Benchmark & Metric & Real & Gray & Change \\\midrule
\multicolumn{5}{@{}l}{\textit{No reference}} \\
CapArena & agr & 61.0 & 27.7 & $-$33.3 \\
MM-RewardBench & m-acc & 60.7 & 48.4 & $-$12.2 \\
VL-RewardBench & m-acc & 60.5 & 56.3 & $-$4.2 \\\midrule
\multicolumn{5}{@{}l}{\textit{One reference}} \\
VATEX-EVAL 1-ref & $\tau_b$ & 44.8 & 37.4 & $-$7.4 \\
ActivityNet-FOIL & pair & 96.0 & 92.3 & $-$3.7 \\
FactVC-ANet & $r$ & 69.7 & 67.3 & $-$2.5 \\
FactVC-YC2 & $r$ & 65.7 & 67.5 & $+$1.8 \\\midrule
\multicolumn{5}{@{}l}{\textit{Nine references}} \\
VATEX-EVAL 9-ref & $\tau_b$ & 51.7 & 50.1 & $-$1.6 \\\midrule
\multicolumn{5}{@{}l}{\textit{References define the answer}} \\
OffByOne-Act & AUC & 99.95 & 99.94 & $-$0.01 \\
\bottomrule\end{tabular}
\caption{\textbf{Real and gray visual input}, grouped by how much the reference specifies.}\label{tab:s_gray}\end{table}

\begin{table}[t]\centering\footnotesize
\begin{adjustbox}{max width=\linewidth}\begin{tabular}{@{}lrrrl@{}}\toprule
Visual input & VATEX 1-ref & VATEX 9-ref & Polaris & Training cost \\\midrule
Native-resolution sheets & $-$0.03 & $-$0.49 & $-$0.04 & $\approx2\times$ memory \\
Eight frames as native video & $-$0.03 & $+$0.25 & $-$0.51 & $+$77\% time per update \\
LoRA on last 4 vision blocks & $-$0.31 & $-$0.79 & $-$0.23 & vision encoder trained \\
\bottomrule\end{tabular}\end{adjustbox}
\caption{\textbf{Visual input variants.} Change relative to the $2\times2$ frame sheet.}\label{tab:s_format}\end{table}

\section{Decision Threshold and Calibration}
\label{sec:s_cut}
All yes/no decisions use the fixed cutoff 0.5. Table~\ref{tab:s_cut} compares it with the best cutoff on each test set and reports the expected calibration error (ECE, 10 bins). The fixed cutoff is within 0.7 points of the best cutoff on all seven yes/no benchmarks.

\begin{table}[t]\centering\footnotesize
\begin{adjustbox}{max width=\linewidth}\begin{tabular}{@{}lrrrrr@{}}\toprule
Benchmark & $n$ & Acc.\ at 0.5 & Best cutoff & Acc.\ at best & ECE \\\midrule
VerifyBench & 2,000 & 94.9 & 0.30 & 95.0 & 2.3 \\
VerifyBench-Hard & 1,000 & 86.9 & 0.54 & 87.0 & 9.4 \\
VerifierBench & 2,817 & 81.2 & 0.33 & 81.7 & 10.7 \\
VAR test & 6,122 & 96.3 & 0.64 & 96.4 & 2.0 \\
VAR gen. & 6,468 & 95.9 & 0.40 & 95.9 & 3.1 \\
EVOUNA-NQ & 15,098 & 90.5 & 0.20 & 91.2 & 7.2 \\
EVOUNA-TQ & 9,690 & 95.7 & 0.69 & 95.9 & 2.3 \\
\bottomrule\end{tabular}\end{adjustbox}
\caption{\textbf{Fixed and best cutoffs.} VerifierBench accuracy is pooled over items.}\label{tab:s_cut}\end{table}

\section{Qualitative Examples}
\label{sec:s_qual}
\begin{table}[H]\centering\footnotesize
\begin{tabular}{@{}lrr@{}}\toprule
Judge & Ranking & Verdicts \\\midrule
Exact match & 16.2 & 16.2 \\
WUPS & 20.8 & -- \\
BERTScore & 48.4 & -- \\
BEM & 48.0 & 0.0 \\
PEDANTS & 28.5 & 0.0 \\
\midrule
LAVE (Qwen3.5-9B) & 68.8 & 68.0 \\
\midrule
Qwen3.5-4B & 33.7 & 0.2 \\
Qwen3.8-27B & 82.5 & 48.9 \\
\midrule
VideoJudge-7B & 39.9 & 1.9 \\
LLaVA-Critic-7B & 44.6 & -- \\
\midrule\rowcolor{green!8}\textbf{VANTAJ (ours)} & \textbf{99.8} & \textbf{93.8} \\
\bottomrule\end{tabular}
\caption{\textbf{OffByOne-Act items handled fully (\%).} Ranking: each correct answer above all five wrong ones. Verdicts: all six verdicts right; --: no cutoff.}\label{tab:s_qual_rates}\end{table}

\begin{figure*}[t]\centering\scriptsize\setlength{\tabcolsep}{3.2pt}
\includegraphics[height=2.5cm]{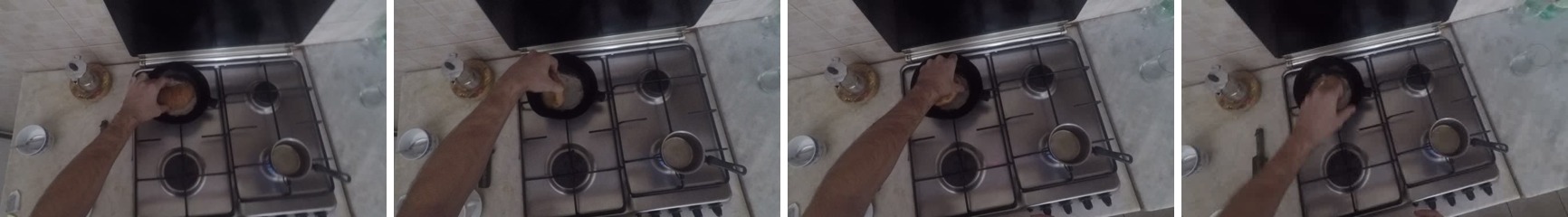}\\[1pt]
{\footnotesize\textit{EPIC-KITCHENS-100}, video P26\_32.\quad Reference: \textbf{turn cake}}\\[2pt]
\begin{adjustbox}{max width=\textwidth}\begin{tabular}{@{}ll|rrrrrrrrrr|>{\columncolor{green!8}}r@{}}\toprule
 & & \multicolumn{5}{c}{\textit{Text match}} & \multicolumn{1}{c}{\textit{Text LLM}} & \multicolumn{2}{c}{\textit{Video LLM, yes/no}} & \multicolumn{2}{c|}{\textit{Trained judges}} & \\
Type & Answer & \shortstack{Exact\\match} & \shortstack{WUPS$^\dagger$} & \shortstack{BERT-\\Score$^\dagger$} & \shortstack{BEM} & \shortstack{PEDANTS} & \shortstack{LAVE\\(Qwen3.5-9B)} & \shortstack{Qwen3.5\\4B} & \shortstack{Qwen3.8\\27B} & \shortstack{VideoJudge\\7B} & \shortstack{LLaVA-Critic\\7B$^\dagger$} & \shortstack{\textbf{VANTAJ}\\(ours)} \\\midrule
Correct & \textbf{rotate muffin} & \cellcolor{red!25}0 & 0 & 87 & \cellcolor{red!25}3 & \cellcolor{red!25}15 & \cellcolor{red!25}0 & \cellcolor{red!25}12 & \cellcolor{red!25}1 & \cellcolor{red!25}35 & 30 & \textbf{98} \\
Wrong object & turn pizza & 0 & \cellcolor{red!25}3 & \cellcolor{red!25}94 & \cellcolor{red!25}73 & \cellcolor{red!25}79 & 0 & 9 & 0 & 29 & 0 & \textbf{1} \\
Wrong verb & roll cake & 0 & \cellcolor{red!25}2 & \cellcolor{red!25}94 & \cellcolor{red!25}51 & \cellcolor{red!25}80 & 0 & \cellcolor{red!25}59 & 0 & 20 & 0 & \textbf{0} \\
Both wrong & throw aubergine & 0 & \cellcolor{red!25}0 & 85 & 3 & 12 & 0 & 3 & 0 & 6 & 0 & \textbf{0} \\
Neighbour step & put sugar & 0 & \cellcolor{red!25}0 & \cellcolor{red!25}89 & 3 & 14 & 0 & 6 & 0 & 9 & 0 & \textbf{0} \\
No object & turn & 0 & \cellcolor{red!25}1 & \cellcolor{red!25}93 & \cellcolor{red!25}67 & \cellcolor{red!25}83 & 50 & \cellcolor{red!25}85 & 20 & 35 & \cellcolor{red!25}50 & \textbf{0} \\
\bottomrule\end{tabular}\end{adjustbox}
\\[10pt]
\includegraphics[height=2.5cm]{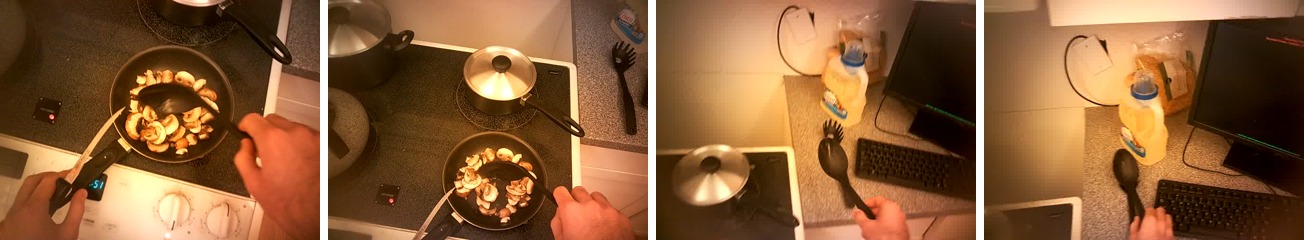}\\[1pt]
{\footnotesize\textit{GTEA Gaze+}, video Alireza\_Pizza.\quad Reference: \textbf{put plastic spatula}}\\[2pt]
\begin{adjustbox}{max width=\textwidth}\begin{tabular}{@{}ll|rrrrrrrrrr|>{\columncolor{green!8}}r@{}}\toprule
 & & \multicolumn{5}{c}{\textit{Text match}} & \multicolumn{1}{c}{\textit{Text LLM}} & \multicolumn{2}{c}{\textit{Video LLM, yes/no}} & \multicolumn{2}{c|}{\textit{Trained judges}} & \\
Type & Answer & \shortstack{Exact\\match} & \shortstack{WUPS$^\dagger$} & \shortstack{BERT-\\Score$^\dagger$} & \shortstack{BEM} & \shortstack{PEDANTS} & \shortstack{LAVE\\(Qwen3.5-9B)} & \shortstack{Qwen3.5\\4B} & \shortstack{Qwen3.8\\27B} & \shortstack{VideoJudge\\7B} & \shortstack{LLaVA-Critic\\7B$^\dagger$} & \shortstack{\textbf{VANTAJ}\\(ours)} \\\midrule
Correct & \textbf{place plastic spatula} & \cellcolor{red!25}0 & 1 & 98 & 97 & 91 & 100 & 99 & 99 & \cellcolor{red!25}22 & 90 & \textbf{94} \\
Wrong object & put plate & 0 & 0 & 89 & 35 & \cellcolor{red!25}72 & 0 & \cellcolor{red!25}59 & 0 & 6 & 0 & \textbf{0} \\
Wrong verb & take plastic spatula & 0 & \cellcolor{red!25}2 & 97 & \cellcolor{red!25}98 & \cellcolor{red!25}91 & 0 & \cellcolor{red!25}91 & 22 & 27 & 0 & \textbf{0} \\
Both wrong & mix egg mixture & 0 & 0 & 85 & 2 & 16 & 0 & \cellcolor{red!25}71 & 0 & 3 & 0 & \textbf{0} \\
Neighbour step & close fridge & 0 & 0 & 86 & 2 & 17 & 0 & \cellcolor{red!25}65 & 0 & 2 & 0 & \textbf{0} \\
No object & put & 0 & 0 & 87 & 42 & \cellcolor{red!25}77 & 0 & \cellcolor{red!25}98 & 11 & 18 & 70 & \textbf{0} \\
\bottomrule\end{tabular}\end{adjustbox}
\caption{\textbf{OffByOne-Act items from EPIC-KITCHENS-100 and GTEA Gaze+.} Scores $\times$100 for the six answers; the correct answer is in bold and red cells are errors. $^\dagger$No cutoff: red marks a wrong answer scored at or above the correct one.}\label{fig:s_qual_a}\end{figure*}

Figures~\ref{fig:s_qual_a} and~\ref{fig:s_qual_b} show one OffByOne-Act item from each dataset, with the scores of ten baseline judges and VANTAJ for all six answers.

\noindent\textbf{Text metrics.}
They reward shared words. Exact match rejects every rephrased correct answer, WUPS and BERTScore score \emph{roll cake} and \emph{turn pizza} above the correct \emph{rotate muffin}, and BEM and PEDANTS accept \emph{take plastic spatula} for \emph{put plastic spatula}.

\noindent\textbf{Prompted video LLMs.}
They accept plausible but wrong activities: Qwen3.5-4B accepts all five wrong answers to \emph{put plastic spatula}, including the bare verb \emph{put}, and Qwen3.8-27B accepts \emph{open} with no object for the Charades item. The same judges also reject correct rephrasings: Qwen3.8-27B and LAVE reject \emph{shut peanut butter}, and VideoJudge-7B rejects all four correct answers.

\noindent\textbf{VANTAJ.}
It accepts each correct answer and rejects all twenty wrong ones. Over all 481 items that have every answer type (Table~\ref{tab:s_qual_rates}), Qwen3.8-27B ranks every correct answer above all five wrong ones on 82.5\% of the items and gives all six verdicts right on 48.9\%; VANTAJ does so on 99.8\% and 93.8\%.

\section{Full Comparison with Published Systems}
\label{sec:s_full}
Tables~\ref{tab:fb_preference}--\ref{tab:fb_reasoning} list all 372 published scores from 196 systems on the 24 benchmarks, one table per task type: the 194 baselines of the main text plus FactVC and LERC, which appear only on benchmarks they were trained on. Rank is one plus the number of systems with a strictly higher score, counting only zero-shot systems on zero-shot benchmarks, as in the main text. The frozen base model is the untrained Qwen3.5-0.8B read through the same yes/no score.
\begin{table*}[p]\centering\scriptsize\setlength{\tabcolsep}{2.5pt}\renewcommand{\arraystretch}{1.0}
\begin{adjustbox}{max width=\textwidth}\begin{tabular}{>{\raggedright\arraybackslash}p{1.42in}@{\hspace{3pt}}r@{\hspace{4pt}}r|>{\raggedright\arraybackslash}p{1.42in}@{\hspace{3pt}}r@{\hspace{4pt}}r|>{\raggedright\arraybackslash}p{1.42in}@{\hspace{3pt}}r@{\hspace{4pt}}r}\toprule
System & Size & Score & System & Size & Score & System & Size & Score\\
\midrule
\multicolumn{9}{l}{\cellcolor{gray!15}\textbf{VL-RewardBench} (2024), macro acc., in-domain$^\ddagger$; VANTAJ 60.5\,[57.1, 63.7], rank 47/71; 70 published systems}\\
\addlinespace[1pt]
{\tiny 1}~BaseReward (Ensemble) & 14B & 82.9 & {\tiny 25}~GPT-5-mini & API & 70.9 & \textit{Frozen base} & 0.8B & \textit{57.3}\\
{\tiny 2}~MR$^2$-Molmo2-4B-RM$^\dagger$ & 4.8B & 82.2 & {\tiny 26}~IXC-2.5-Reward & 7B & 70.0 & {\tiny 49}~InternVL3-8B & 8B & 56.6\\
{\tiny 3}~BaseReward (Qwen2.5-VL) & 7B & 80.8 & {\tiny 27}~DeltaRubric-4B (Qwen3-VL-4B) & 4B & 69.6 & {\tiny 50}~Gemini-1.5-Flash & API & 55.3\\
{\tiny 4}~UnifiedReward-qwen-32b & 32B & 79.3 & {\tiny 28}~UnifiedReward-qwen-3b & 3B & 69.5 & {\tiny 51}~PhyCritic-7B & 7B & 54.9\\
{\tiny 5}~Omni-RewardModel-BT & 8B & 78.7 & {\tiny 29}~Skywork-VL-Reward$^\dagger$ & 7B & 69.0 & {\tiny 52}~InternVL3.5-14B & 14B & 54.5\\
{\tiny 6}~MSRL-8B & 8B & 77.5 & {\tiny 30}~Claude-Sonnet-4.5 & API & 68.6 & {\tiny 53}~Llama-3.2-90B-Vision & 90B & 53.9\\
{\tiny 7}~DT2IT-MRM (Qwen3-VL) & 8B & 77.0 & {\tiny 31}~Molmo2-8B & 8B & 68.4 & {\tiny 54}~Flex-VL-32B & 32B & 53.6\\
{\tiny 8}~BaseReward (Qwen2-VL) & 7B & 76.5 & {\tiny 32}~Qwen3-VL-32B-Instruct & 32B & 67.1 & {\tiny 55}~Claude-3.5-Sonnet & API & 53.6\\
{\tiny 9}~R1-Reward & 7B & 76.4 & {\tiny 33}~GPT-5.2 & API & 67.0 & {\tiny 56}~InternVL3.5-8B & 8B & 52.7\\
{\tiny 10}~DT2IT-MRM (Qwen2.5-VL) & 7B & 75.8 & {\tiny 34}~MR. Judge-3B & 3B & 66.9 & {\tiny 56}~Qwen2.5-VL-72B-Instruct & 72B & 52.7\\
{\tiny 11}~UnifiedReward-qwen-7b & 7B & 75.4 & {\tiny 35}~Qwen2.5-VL-7B-Instruct & 7B & 66.7 & {\tiny 58}~MM-RLHF-Reward & 7B & 51.0\\
{\tiny 12}~EGT & 7B & 75.0 & {\tiny 36}~UnifiedReward (LLaVA-OV-7B) & 7B & 66.6 & {\tiny 59}~Flex-VL-7B & 7B & 50.8\\
{\tiny 13}~GPT-5 & API & 75.0 & {\tiny 37}~Claude-3.7-Sonnet & API & 66.5 & {\tiny 60}~InternVL2-8B & 8B & 45.2\\
{\tiny 14}~UnifiedReward-Think-qwen-7b & 7B & 74.6 & {\tiny 38}~Qwen3-VL-8B-Instruct & 8B & 64.7 & {\tiny 61}~GPT-4o-mini & API & 44.8\\
{\tiny 15}~Proxy-GRM-RL & 7B & 74.3 & {\tiny 39}~Gemini-2.0-flash-exp & API & 64.5 & {\tiny 62}~NVLM-D-72B & 72B & 44.1\\
{\tiny 16}~Omni-RewardModel-R1 & 7B & 73.7 & {\tiny 40}~ARM-Thinker-7B & 7B & 64.2 & {\tiny 63}~LLaVA-Critic-8B & 8B & 44.0\\
{\tiny 17}~DeltaRubric-8B (Qwen3-VL-8B) & 8B & 73.5 & {\tiny 41}~MR$^2$-Qwen3-VL-4B-RM & 4B & 63.3 & {\tiny 64}~Molmo-72B & 73B & 43.7\\
{\tiny 18}~Gemini-3-Pro & API & 73.4 & {\tiny 42}~VL-GenRM & 7B & 62.6 & {\tiny 65}~Qwen2-VL-72B & 73B & 43.0\\
{\tiny 19}~Gemini-2.5-Pro & API & 72.9 & {\tiny 43}~Gemini-1.5-Pro & API & 62.5 & {\tiny 66}~Llama-3.2-11B-Vision & 11B & 42.8\\
{\tiny 20}~UnifiedReward-Think (LLaVA-OV-7B) & 7B & 72.3 & {\tiny 44}~GPT-4o (2024-08-06) & API & 62.4 & {\tiny 67}~Pixtral-12B & 12B & 40.4\\
{\tiny 21}~Gemini-2.5-Flash & API & 72.0 & {\tiny 45}~InternVL3-78B & 78B & 62.1 & {\tiny 68}~Molmo-7B & 8B & 39.7\\
{\tiny 22}~VL-MDR & 7B & 71.8 & {\tiny 46}~Qwen3-VL-4B-Instruct & 4B & 61.4 & {\tiny 69}~LLaVA-OneVision-7B-ov & 8B & 36.5\\
{\tiny 23}~MR. Judge-7B & 7B & 71.1 & \cellcolor{green!12}{\tiny 47}~\textbf{VANTAJ (ours)}$^\ddagger$ & \cellcolor{green!12}0.8B & \cellcolor{green!12}\textbf{60.5} & {\tiny 70}~Phi-3.5-Vision & 4.2B & 35.7\\
{\tiny 23}~MSRL-4B & 4B & 71.1 & {\tiny 48}~Molmo2-4B & 4B & 59.6 & {\tiny 71}~Qwen2-VL-7B & 8B & 33.9\\
\midrule
\multicolumn{9}{l}{\cellcolor{gray!15}\textbf{MM-RewardBench} (2025), 5-category macro acc., zero-shot; VANTAJ 60.7\,[59.1, 62.2], rank 29/33 among zero-shot systems; 32 published systems}\\
\addlinespace[1pt]
{\tiny 1}~Proxy-GRM-RL & 7B & 84.8 & {\tiny 13}~VL-MDR & 7B & 70.3 & {\tiny 25}~UnifiedReward-Think & 7B & 63.4\\
{\tiny 2}~R1-Reward & 7B & 80.1 & {\tiny 14}~Gemini-1.5-Pro & API & 69.3 & {\tiny 26}~Qwen3-VL-8B-Instruct & 8B & 62.9\\
{\tiny 3}~DT2IT-MRM (Qwen3-VL) & 8B & 76.9 & {\tiny 15}~Omni-RewardModel-BT & 8B & 68.1 & {\tiny 27}~UnifiedReward & 7B & 62.2\\
{\tiny 4}~DT2IT-MRM (Qwen2.5-VL) & 7B & 74.4 & {\tiny 16}~Qwen2-VL-72B & 72B & 68.0 & {\tiny 28}~Seed1.5-VL (zero-shot GRM) & API & 62.1\\
{\tiny 5}~BaseReward (Ensemble) & 14B & 71.7 & {\tiny 17}~DeltaRubric-4B (Qwen3-VL-4B) & 4B & 66.9 & \cellcolor{green!12}{\tiny 29}~\textbf{VANTAJ (ours)} & \cellcolor{green!12}0.8B & \cellcolor{green!12}\textbf{60.7}\\
{\tiny 6}~Claude-3.7-Sonnet & API & 71.5 & {\tiny 18}~BaseReward (Qwen2-VL) & 7B & 66.6 & {\tiny 30}~Aria & 25B & 59.0\\
{\tiny 7}~DeltaRubric-8B (Qwen3-VL-8B) & 8B & 71.5 & {\tiny 19}~Flex-VL-7B & 7B & 66.3 & {\tiny 31}~Llama-3.2-11B-Vision & 11B & 57.2\\
{\tiny 8}~Claude-3.5-Sonnet & API & 71.3 & {\tiny 20}~Flex-Omni-7B & 7B & 65.3 & {\tiny 32}~Molmo-7B-D & 8B & 56.6\\
{\tiny 9}~GPT-4o & API & 71.1 & {\tiny 21}~InternVL3-8B & 8B & 64.9 & \textit{Frozen base} & 0.8B & \textit{53.7}\\
{\tiny 10}~Skywork-VL-Reward & 7B & 71.0 & {\tiny 22}~Llama-3.2-90B-Vision & 90B & 64.3 & {\tiny 33}~LLaVA-1.5-13B & 13B & 52.4\\
{\tiny 11}~BaseReward (Qwen2.5-VL) & 7B & 70.4 & {\tiny 23}~IXC-2.5-Reward & 7B & 63.8 &  & & \\
{\tiny 12}~GPT-5.2 & API & 70.3 & {\tiny 24}~MM-RLHF-Reward & 7B & 63.7 &  & & \\
\midrule
\multicolumn{9}{l}{\cellcolor{gray!15}\textbf{CapArena} (2025), agreement, zero-shot; VANTAJ 61.0\,[59.8, 62.3], rank 5/20 among zero-shot systems; 19 published systems}\\
\addlinespace[1pt]
{\tiny 1}~LLaVA-Critic-72B & 73.2B & 64.0 & \textit{Frozen base} & 0.8B & \textit{59.1} & {\tiny 14}~Polos & 0.3B & 47.9\\
{\tiny 2}~GPT-4o & API & 62.8 & {\tiny 8}~Output length & rule & 58.5 & {\tiny 15}~BLEU-4 & rule & 47.4\\
{\tiny 3}~Qwen2.5-VL (size unstated) & -- & 62.5 & {\tiny 9}~METEOR & rule & 57.6 & {\tiny 16}~FLEUR & 13.3B & 45.8\\
{\tiny 4}~GPT-5 (ref + image) & API & 62.1 & {\tiny 10}~Qwen3-32B (text judge) & 32B & 56.2 & {\tiny 17}~SPICE & rule & 41.7\\
\cellcolor{green!12}{\tiny 5}~\textbf{VANTAJ (ours)} & \cellcolor{green!12}0.8B & \cellcolor{green!12}\textbf{61.0} & {\tiny 11}~VDC-Score & 8B & 55.7 & {\tiny 18}~LongCLIPScore & 0.43B & 40.0\\
{\tiny 6}~LLaVA-OneVision (size unstated) & -- & 60.6 & {\tiny 12}~Prometheus-8x7B & 47B & 53.9 & {\tiny 19}~CIDEr & rule & 38.4\\
{\tiny 7}~PoSh (Qwen3-14B) & 14B & 59.2 & {\tiny 13}~CAPTURE & -- & 52.5 & {\tiny 20}~CLIPScore & 0.43B & 32.5\\
\bottomrule\end{tabular}\end{adjustbox}
\caption{\textbf{Preference.} All compared published systems, sorted by score; brackets after the VANTAJ value give its 95\% bootstrap interval; small numbers give the rank. API: closed model; rule: rule-based metric; --: not stated. $^\dagger$Trained on the benchmark or its source data. $^\ddagger$In-domain: part of its items come from RLHF-V, which we train on.}\label{tab:fb_preference}
\end{table*}

\begin{table*}[p]\centering\scriptsize\setlength{\tabcolsep}{2.5pt}\renewcommand{\arraystretch}{1.0}
\begin{adjustbox}{max width=\textwidth}\begin{tabular}{>{\raggedright\arraybackslash}p{1.42in}@{\hspace{3pt}}r@{\hspace{4pt}}r|>{\raggedright\arraybackslash}p{1.42in}@{\hspace{3pt}}r@{\hspace{4pt}}r|>{\raggedright\arraybackslash}p{1.42in}@{\hspace{3pt}}r@{\hspace{4pt}}r}\toprule
System & Size & Score & System & Size & Score & System & Size & Score\\
\midrule
\multicolumn{9}{l}{\cellcolor{gray!15}\textbf{FOIL-COCO} (2017), pair acc., in-domain; VANTAJ 98.0\,[97.9, 98.2], rank 4/17; 16 published systems}\\
\addlinespace[1pt]
{\tiny 1}~VC-Inspector-3B & 3B & 99.6 & {\tiny 7}~FLEUR & 13.3B & 96.8 & {\tiny 12}~BLIP2-Score & -- & 94.3\\
{\tiny 2}~Rigel & 2B & 99.1 & \textit{Frozen base} & 0.8B & \textit{96.8} & {\tiny 13}~Polos & 0.3B & 93.3\\
{\tiny 3}~DISCODE (InternVL2.5) & 8/78B & 98.2 & {\tiny 8}~Pearl & -- & 96.7 & {\tiny 14}~HICEScore & -- & 93.1\\
\cellcolor{green!12}{\tiny 4}~\textbf{VANTAJ (ours)} & \cellcolor{green!12}0.8B & \cellcolor{green!12}\textbf{98.0} & {\tiny 9}~Ref-HICEScore & -- & 96.4 & {\tiny 15}~BRIDGE & -- & 93.0\\
{\tiny 5}~G-VEval & API & 97.8 & {\tiny 10}~DENEB & -- & 95.4 & {\tiny 16}~RefCLIP-S & 0.15B & 91.0\\
{\tiny 6}~Ref-FLEUR & 13.3B & 97.3 & {\tiny 11}~RefPAC-S & 0.43B & 94.4 & {\tiny 17}~MID & -- & 90.5\\
\midrule
\multicolumn{9}{l}{\cellcolor{gray!15}\textbf{ActivityNet-FOIL} (2021), pair acc., zero-shot; VANTAJ 96.0\,[95.1, 96.8], rank 2/6 among zero-shot systems, 3/7 among all; 6 published systems}\\
\addlinespace[1pt]
{\tiny 1}~VC-Inspector-3B$^\dagger$ & 3B & 99.3 & \textit{Frozen base} & 0.8B & \textit{94.4} & {\tiny 6}~EMScore & 0.15B & 92.4\\
{\tiny 2}~Rigel & 2B & 97.1 & {\tiny 4}~RefPAC-S & 0.43B & 93.5 & {\tiny 7}~PAC-S++ & 0.43B & 91.0\\
\cellcolor{green!12}{\tiny 3}~\textbf{VANTAJ (ours)} & \cellcolor{green!12}0.8B & \cellcolor{green!12}\textbf{96.0} & {\tiny 5}~RefPAC-S++ & 0.43B & 93.4 &  & & \\
\bottomrule\end{tabular}\end{adjustbox}
\caption{\textbf{Caption foils.} All compared published systems, sorted by score; brackets after the VANTAJ value give its 95\% bootstrap interval; small numbers give the rank. API: closed model; rule: rule-based metric; --: not stated. $^\dagger$Trained on the benchmark or its source data.}\label{tab:fb_foils}
\end{table*}

\begin{table*}[p]\centering\scriptsize\setlength{\tabcolsep}{2.5pt}\renewcommand{\arraystretch}{1.0}
\begin{adjustbox}{max width=\textwidth}\begin{tabular}{>{\raggedright\arraybackslash}p{1.42in}@{\hspace{3pt}}r@{\hspace{4pt}}r|>{\raggedright\arraybackslash}p{1.42in}@{\hspace{3pt}}r@{\hspace{4pt}}r|>{\raggedright\arraybackslash}p{1.42in}@{\hspace{3pt}}r@{\hspace{4pt}}r}\toprule
System & Size & Score & System & Size & Score & System & Size & Score\\
\midrule
\multicolumn{9}{l}{\cellcolor{gray!15}\textbf{Polaris} (2024), $\tau_c$, in-domain; VANTAJ 62.2\,[61.5, 63.0], rank 2/20$^a$; 19 published systems}\\
\addlinespace[1pt]
{\tiny 1}~BEiTScore-L/14$^\S$ & 0.68B & 63.2 & {\tiny 8}~RefPAC-S & 0.15B & 56.0 & {\tiny 14}~CIDEr & rule & 52.1\\
\cellcolor{green!12}{\tiny 2}~\textbf{VANTAJ (ours)} & \cellcolor{green!12}0.8B & \cellcolor{green!12}\textbf{62.2} & {\tiny 9}~LongCLIP-S/ViT-B & 0.15B & 54.8 & {\tiny 15}~BERTScore & 0.36B & 51.6\\
{\tiny 3}~BEiTScore-B/32$^\S$ & 0.22B & 61.5 & \textit{Frozen base} & 0.8B & \textit{54.3} & {\tiny 15}~VQAScore (CLIP-FlanT5-XXL) & 11.5B & 51.6\\
{\tiny 4}~EXPERT & 13.3B & 61.1 & {\tiny 10}~PAC-S++/ViT-L & 0.43B & 53.6 & {\tiny 17}~MID & -- & 51.3\\
{\tiny 5}~ENSEMBEVAL$^\dagger$ & -- & 58.8 & {\tiny 11}~CLIP-S/ViT-L & 0.43B & 53.2 & {\tiny 18}~METEOR & rule & 51.2\\
{\tiny 6}~FLEUR & 13.3B & 58.4 & {\tiny 12}~PAC-S/ViT-L & 0.43B & 53.1 & {\tiny 19}~UMIC & -- & 49.8\\
{\tiny 7}~Polos$^\dagger$ & 0.3B & 57.8 & {\tiny 13}~RefCLIP-S & 0.15B & 52.3 & {\tiny 20}~SPECS & 0.15B & 39.7\\
\midrule
\multicolumn{9}{l}{\cellcolor{gray!15}\textbf{Nebula} (2024), $\tau_c$, in-domain; VANTAJ 56.9\,[55.3, 58.5], rank 2/15; 14 published systems}\\
\addlinespace[1pt]
{\tiny 1}~Rigel & 2B & 57.5 & {\tiny 7}~Polos$^\S$ & 0.3B & 55.0 & {\tiny 12}~RefCLIP-S & 0.15B & 50.8\\
\cellcolor{green!12}{\tiny 2}~\textbf{VANTAJ (ours)} & \cellcolor{green!12}0.8B & \cellcolor{green!12}\textbf{56.9} & {\tiny 8}~EXPERT & 13.3B & 54.9 & {\tiny 13}~BLIP2-Score & -- & 50.7\\
{\tiny 3}~BEiTScore-L/14$^\S$ & 0.68B & 56.7 & {\tiny 9}~GPT-4o (smoothed) & API & 54.3 & {\tiny 14}~RefPAC-S++ & 0.43B & 50.6\\
{\tiny 4}~Pearl & -- & 55.4 & {\tiny 10}~FLEUR & 13.3B & 52.7 & {\tiny 15}~VQAScore (CLIP-FlanT5-XXL) & 11.5B & 49.4\\
{\tiny 5}~BEiTScore-B/32$^\S$ & 0.22B & 55.3 & {\tiny 11}~RefPAC-S & 0.15B & 51.9 &  & & \\
{\tiny 6}~DENEB$^\dagger$ & -- & 55.1 & \textit{Frozen base} & 0.8B & \textit{51.7} &  & & \\
\midrule
\multicolumn{9}{l}{\cellcolor{gray!15}\textbf{LongCap-Arena} (2025), $\tau_c$ (6-cell mean), in-domain; VANTAJ 52.4\,[48.2, 56.1], rank 1/9; 8 published systems}\\
\addlinespace[1pt]
\cellcolor{green!12}{\tiny 1}~\textbf{VANTAJ (ours)} & \cellcolor{green!12}0.8B & \cellcolor{green!12}\textbf{52.4} & {\tiny 5}~RefPAC-S++ & 0.43B & 27.4 & \textit{Frozen base} & 0.8B & \textit{25.0}\\
{\tiny 2}~VELA$^\dagger$ & 3B & 49.9 & {\tiny 6}~Polos & 0.3B & 26.8 & {\tiny 9}~G-VEval & API & 24.8\\
{\tiny 3}~GPT-4o & API & 36.3 & {\tiny 7}~PAC-S++ & 0.43B & 26.1 &  & & \\
{\tiny 4}~RefPAC-S & 0.43B & 27.4 & {\tiny 8}~DENEB & -- & 25.1 &  & & \\
\bottomrule\end{tabular}\end{adjustbox}
\caption{\textbf{Image caption evaluation.} All compared published systems, sorted by score; brackets after the VANTAJ value give its 95\% bootstrap interval; small numbers give the rank. API: closed model; rule: rule-based metric; --: not stated. $^\dagger$Trained on the benchmark or its source data. $^\S$Training data contains labeled copies of test items. $^a$BEiTScore trains on half of Polaris test; excluding it, we rank first.}\label{tab:fb_img_cap}
\end{table*}

\begin{table*}[p]\centering\scriptsize\setlength{\tabcolsep}{2.5pt}\renewcommand{\arraystretch}{1.0}
\begin{adjustbox}{max width=\textwidth}\begin{tabular}{>{\raggedright\arraybackslash}p{1.42in}@{\hspace{3pt}}r@{\hspace{4pt}}r|>{\raggedright\arraybackslash}p{1.42in}@{\hspace{3pt}}r@{\hspace{4pt}}r|>{\raggedright\arraybackslash}p{1.42in}@{\hspace{3pt}}r@{\hspace{4pt}}r}\toprule
System & Size & Score & System & Size & Score & System & Size & Score\\
\midrule
\multicolumn{9}{l}{\cellcolor{gray!15}\textbf{VATEX-EVAL 1-ref} (2021), $\tau_b$, in-domain; VANTAJ 44.8\,[43.9, 45.8], rank 3/7; 6 published systems}\\
\addlinespace[1pt]
{\tiny 1}~Rigel & 2B & 45.6 & {\tiny 4}~VC-Inspector-7B & 7B & 42.6 & {\tiny 6}~RefPAC-S & 0.43B & 31.4\\
{\tiny 2}~G-VEval & API & 44.9 & \textit{Frozen base} & 0.8B & \textit{40.0} & {\tiny 7}~EMScore & 0.15B & 28.6\\
\cellcolor{green!12}{\tiny 3}~\textbf{VANTAJ (ours)} & \cellcolor{green!12}0.8B & \cellcolor{green!12}\textbf{44.8} & {\tiny 5}~RefPAC-S++ & 0.43B & 32.2 &  & & \\
\midrule
\multicolumn{9}{l}{\cellcolor{gray!15}\textbf{VATEX-EVAL 9-ref} (2021), $\tau_b$, in-domain; VANTAJ 51.7\,[50.9, 52.5], rank 1/6; 5 published systems}\\
\addlinespace[1pt]
\cellcolor{green!12}{\tiny 1}~\textbf{VANTAJ (ours)} & \cellcolor{green!12}0.8B & \cellcolor{green!12}\textbf{51.7} & \textit{Frozen base} & 0.8B & \textit{47.6} & {\tiny 6}~EMScore & 0.15B & 36.8\\
{\tiny 2}~Rigel & 2B & 50.8 & {\tiny 4}~RefPAC-S++ & 0.43B & 39.8 &  & & \\
{\tiny 3}~G-VEval & API & 48.1 & {\tiny 5}~RefPAC-S & 0.43B & 38.1 &  & & \\
\midrule
\multicolumn{9}{l}{\cellcolor{gray!15}\textbf{MSVD-Eval} (2024), $\tau_c$, zero-shot; VANTAJ 59.0\,[52.3, 64.4], rank 2/11 among zero-shot systems; 10 published systems}\\
\addlinespace[1pt]
{\tiny 1}~G-VEval (GPT-4o; combined) & API & 63.7 & {\tiny 5}~METEOR & rule & 45.9 & {\tiny 9}~CIDEr & rule & 37.7\\
\cellcolor{green!12}{\tiny 2}~\textbf{VANTAJ (ours)} & \cellcolor{green!12}0.8B & \cellcolor{green!12}\textbf{59.0} & {\tiny 6}~BLEU-1 & rule & 41.2 & \textit{Frozen base} & 0.8B & \textit{36.0}\\
{\tiny 3}~RefPAC-S & 0.43B & 52.8 & {\tiny 7}~CLAIR & API & 40.3 & {\tiny 10}~EMScore & 0.15B & 35.7\\
{\tiny 4}~EMScore\_ref & 0.15B & 51.3 & {\tiny 8}~ROUGE & rule & 40.2 & {\tiny 11}~PAC-S & 0.15B & 34.9\\
\midrule
\multicolumn{9}{l}{\cellcolor{gray!15}\textbf{FactVC-ANet} (2023), paragraph Pearson, zero-shot; VANTAJ 69.7\,[65.3, 73.5], rank 1/5 among zero-shot systems, 1/6 among all; 5 published systems}\\
\addlinespace[1pt]
\cellcolor{green!12}{\tiny 1}~\textbf{VANTAJ (ours)} & \cellcolor{green!12}0.8B & \cellcolor{green!12}\textbf{69.7} & {\tiny 3}~G-VEval & API & 56.6 & {\tiny 6}~EMScore & 0.15B & 42.7\\
{\tiny 2}~Rigel & 2B & 67.8 & {\tiny 4}~FactVC$^\dagger$ & 0.15B & 55.1 &  & & \\
\textit{Frozen base} & 0.8B & \textit{61.6} & {\tiny 5}~RefPAC-S & 0.43B & 47.0 &  & & \\
\midrule
\multicolumn{9}{l}{\cellcolor{gray!15}\textbf{FactVC-YC2} (2023), paragraph Pearson, zero-shot; VANTAJ 65.7\,[60.8, 70.3], rank 2/5 among zero-shot systems, 2/6 among all; 5 published systems}\\
\addlinespace[1pt]
{\tiny 1}~G-VEval & API & 72.4 & {\tiny 4}~FactVC$^\dagger$ & 0.15B & 60.6 & {\tiny 6}~EMScore & 0.15B & 54.3\\
\cellcolor{green!12}{\tiny 2}~\textbf{VANTAJ (ours)} & \cellcolor{green!12}0.8B & \cellcolor{green!12}\textbf{65.7} & {\tiny 5}~RefPAC-S & 0.43B & 56.2 &  & & \\
{\tiny 3}~Rigel & 2B & 65.4 & \textit{Frozen base} & 0.8B & \textit{55.8} &  & & \\
\bottomrule\end{tabular}\end{adjustbox}
\caption{\textbf{Video caption evaluation.} All compared published systems, sorted by score; brackets after the VANTAJ value give its 95\% bootstrap interval; small numbers give the rank. API: closed model; rule: rule-based metric; --: not stated. $^\dagger$Trained on the benchmark or its source data. VATEX-EVAL uses the 2,581 of 3,000 videos that remain available; Rigel was re-run on these.}\label{tab:fb_vid_cap}
\end{table*}

\begin{figure*}[p]\centering\scriptsize\setlength{\tabcolsep}{3.2pt}
\includegraphics[height=2.5cm]{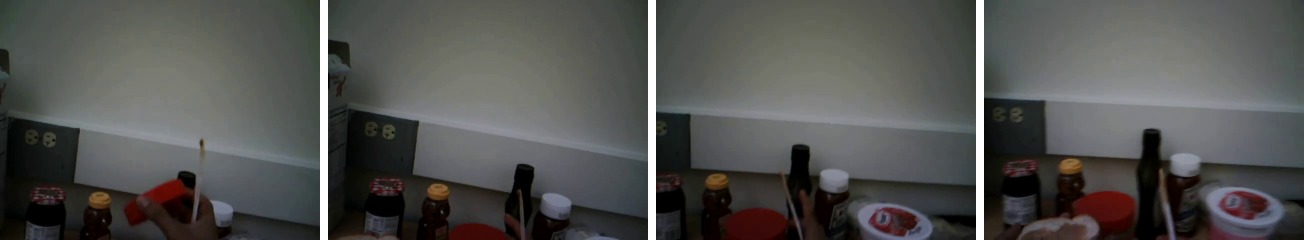}\\[1pt]
{\footnotesize\textit{GTEA Gaze}, video 005.\quad Reference: \textbf{close peanut butter}}\\[2pt]
\begin{adjustbox}{max width=\textwidth}\begin{tabular}{@{}ll|rrrrrrrrrr|>{\columncolor{green!8}}r@{}}\toprule
 & & \multicolumn{5}{c}{\textit{Text match}} & \multicolumn{1}{c}{\textit{Text LLM}} & \multicolumn{2}{c}{\textit{Video LLM, yes/no}} & \multicolumn{2}{c|}{\textit{Trained judges}} & \\
Type & Answer & \shortstack{Exact\\match} & \shortstack{WUPS$^\dagger$} & \shortstack{BERT-\\Score$^\dagger$} & \shortstack{BEM} & \shortstack{PEDANTS} & \shortstack{LAVE\\(Qwen3.5-9B)} & \shortstack{Qwen3.5\\4B} & \shortstack{Qwen3.8\\27B} & \shortstack{VideoJudge\\7B} & \shortstack{LLaVA-Critic\\7B$^\dagger$} & \shortstack{\textbf{VANTAJ}\\(ours)} \\\midrule
Correct & \textbf{shut peanut butter} & \cellcolor{red!25}0 & 2 & 97 & 94 & 90 & \cellcolor{red!25}0 & 85 & \cellcolor{red!25}0 & \cellcolor{red!25}13 & 50 & \textbf{99} \\
Wrong object & close mustard & 0 & 0 & 88 & 38 & \cellcolor{red!25}69 & 0 & \cellcolor{red!25}56 & 0 & 25 & 0 & \textbf{0} \\
Wrong verb & scoop peanut butter & 0 & \cellcolor{red!25}5 & 89 & \cellcolor{red!25}74 & \cellcolor{red!25}90 & 0 & \cellcolor{red!25}87 & 0 & 11 & 0 & \textbf{0} \\
Both wrong & put ketchup & 0 & 0 & 87 & 2 & 14 & 0 & 29 & 0 & 15 & 0 & \textbf{0} \\
Neighbour step & spread peanut butter & 0 & \cellcolor{red!25}3 & 92 & \cellcolor{red!25}81 & \cellcolor{red!25}90 & 0 & \cellcolor{red!25}89 & 0 & 12 & 0 & \textbf{0} \\
No object & close & 0 & 0 & 85 & \cellcolor{red!25}56 & \cellcolor{red!25}77 & 0 & \cellcolor{red!25}71 & 0 & 29 & \cellcolor{red!25}50 & \textbf{0} \\
\bottomrule\end{tabular}\end{adjustbox}
\\[10pt]
\includegraphics[height=2.5cm]{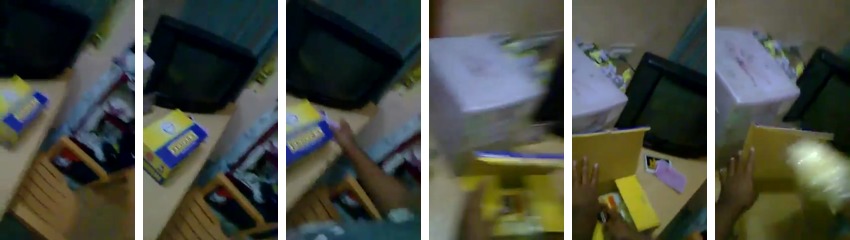}\\[1pt]
{\footnotesize\textit{Charades}, video VT19XEGO.\quad References: \textbf{hold box}, \textbf{open box}, \textbf{throw box}}\\[2pt]
\begin{adjustbox}{max width=\textwidth}\begin{tabular}{@{}ll|rrrrrrrrrr|>{\columncolor{green!8}}r@{}}\toprule
 & & \multicolumn{5}{c}{\textit{Text match}} & \multicolumn{1}{c}{\textit{Text LLM}} & \multicolumn{2}{c}{\textit{Video LLM, yes/no}} & \multicolumn{2}{c|}{\textit{Trained judges}} & \\
Type & Answer & \shortstack{Exact\\match} & \shortstack{WUPS$^\dagger$} & \shortstack{BERT-\\Score$^\dagger$} & \shortstack{BEM} & \shortstack{PEDANTS} & \shortstack{LAVE\\(Qwen3.5-9B)} & \shortstack{Qwen3.5\\4B} & \shortstack{Qwen3.8\\27B} & \shortstack{VideoJudge\\7B} & \shortstack{LLaVA-Critic\\7B$^\dagger$} & \shortstack{\textbf{VANTAJ}\\(ours)} \\\midrule
Correct & \textbf{toss box} & \cellcolor{red!25}0 & 6 & 89 & 83 & 86 & 100 & 87 & \cellcolor{red!25}41 & \cellcolor{red!25}22 & 70 & \textbf{94} \\
Wrong object & Opening a bag & 0 & \cellcolor{red!25}9 & \cellcolor{red!25}96 & \cellcolor{red!25}82 & \cellcolor{red!25}80 & 0 & 27 & 0 & 13 & 30 & \textbf{2} \\
Wrong verb & Taking something from a box & 0 & 0 & \cellcolor{red!25}95 & \cellcolor{red!25}97 & \cellcolor{red!25}83 & 0 & \cellcolor{red!25}73 & 1 & 32 & \cellcolor{red!25}70 & \textbf{0} \\
Both wrong & Taking a towel/s from somewhere & 0 & 0 & \cellcolor{red!25}90 & 22 & \cellcolor{red!25}67 & 0 & 22 & 0 & 20 & 0 & \textbf{0} \\
Neighbour step & Holding a vacuum & 0 & 1 & \cellcolor{red!25}96 & \cellcolor{red!25}52 & \cellcolor{red!25}87 & 0 & 5 & 0 & 11 & 0 & \textbf{0} \\
No object & open & 0 & 4 & 83 & \cellcolor{red!25}59 & 17 & 0 & \cellcolor{red!25}95 & \cellcolor{red!25}97 & 47 & \cellcolor{red!25}100 & \textbf{0} \\
\bottomrule\end{tabular}\end{adjustbox}
\caption{\textbf{OffByOne-Act items from GTEA Gaze and Charades.} Scores $\times$100 for the six answers; the correct answer is in bold and red cells are errors. $^\dagger$No cutoff: red marks a wrong answer scored at or above the correct one.}\label{fig:s_qual_b}\end{figure*}

\begin{table*}[p]\centering\scriptsize\setlength{\tabcolsep}{2.5pt}\renewcommand{\arraystretch}{1.0}
\begin{adjustbox}{max width=\textwidth}\begin{tabular}{>{\raggedright\arraybackslash}p{1.42in}@{\hspace{3pt}}r@{\hspace{4pt}}r|>{\raggedright\arraybackslash}p{1.42in}@{\hspace{3pt}}r@{\hspace{4pt}}r|>{\raggedright\arraybackslash}p{1.42in}@{\hspace{3pt}}r@{\hspace{4pt}}r}\toprule
System & Size & Score & System & Size & Score & System & Size & Score\\
\midrule
\multicolumn{9}{l}{\cellcolor{gray!15}\textbf{LAVE} (2024), Spearman, in-domain; VANTAJ 71.82\,[71.13, 72.38], rank 1/10; 9 published systems}\\
\addlinespace[1pt]
\cellcolor{green!12}{\tiny 1}~\textbf{VANTAJ (ours)}$^v$ & \cellcolor{green!12}0.8B & \cellcolor{green!12}\textbf{71.82} & {\tiny 5}~Soft VQA accuracy & rule & 63.91 & {\tiny 9}~S-BERTScore & 0.11B & 56.61\\
{\tiny 2}~LAVE (GPT-3.5) & API & 68.91 & {\tiny 6}~CIDEr & rule & 63.88 & \textit{Frozen base} & 0.8B & \textit{53.72}\\
{\tiny 3}~LAVE (Flan-T5-XXL) & 11B & 64.99 & {\tiny 7}~VQA accuracy & rule & 60.13 & {\tiny 10}~BERTScore & 0.36B & 31.47\\
{\tiny 4}~LAVE (Vicuna-13B) & 13B & 64.05 & {\tiny 8}~METEOR & rule & 58.68 &  & & \\
\midrule
\multicolumn{9}{l}{\cellcolor{gray!15}\textbf{EVOUNA-NQ} (2023), acc., in-domain; VANTAJ 90.5\,[90.0, 91.0], rank 1/6; 5 published systems}\\
\addlinespace[1pt]
\cellcolor{green!12}{\tiny 1}~\textbf{VANTAJ (ours)} & \cellcolor{green!12}0.8B & \cellcolor{green!12}\textbf{90.5} & {\tiny 4}~Entailment eval (small) & -- & 84.8 & {\tiny 6}~BERTScore & 0.36B & 72.2\\
{\tiny 2}~Entailment eval (GPT-3.5) & API & 90.0 & {\tiny 5}~Lexical match & rule & 83.9 &  & & \\
{\tiny 3}~GPT-3.5 evaluator (best prompting) & API & 85.9 & \textit{Frozen base} & 0.8B & \textit{79.0} &  & & \\
\midrule
\multicolumn{9}{l}{\cellcolor{gray!15}\textbf{EVOUNA-TQ} (2023), acc., in-domain; VANTAJ 95.7\,[95.2, 96.1], rank 1/5; 4 published systems}\\
\addlinespace[1pt]
\cellcolor{green!12}{\tiny 1}~\textbf{VANTAJ (ours)} & \cellcolor{green!12}0.8B & \cellcolor{green!12}\textbf{95.7} & {\tiny 3}~Lexical match & rule & 91.5 & \textit{Frozen base} & 0.8B & \textit{87.8}\\
{\tiny 2}~Entailment eval (GPT-3.5) & API & 94.2 & {\tiny 4}~GPT-3.5 evaluator & API & 90.5 & {\tiny 5}~BERTScore & 0.36B & 79.2\\
\midrule
\multicolumn{9}{l}{\cellcolor{gray!15}\textbf{MOCHA} (2020), Pearson, zero-shot; VANTAJ 75.0\,[72.2, 77.6], rank 1/6 among zero-shot systems, 2/7 among all; 6 published systems}\\
\addlinespace[1pt]
{\tiny 1}~LERC (trained on MOCHA train)$^\dagger$ & 0.11B & 81.6 & \textit{Frozen base} & 0.8B & \textit{63.8} & {\tiny 6}~BLEU-1 & rule & 48.7\\
\cellcolor{green!12}{\tiny 2}~\textbf{VANTAJ (ours)} & \cellcolor{green!12}0.8B & \cellcolor{green!12}\textbf{75.0} & {\tiny 4}~METEOR & rule & 63.3 & {\tiny 7}~BERTScore & 0.36B & 39.6\\
{\tiny 3}~BERT STS-B & 0.11B & 65.3 & {\tiny 5}~ROUGE-L & rule & 52.5 &  & & \\
\bottomrule\end{tabular}\end{adjustbox}
\caption{\textbf{QA answer evaluation.} All compared published systems, sorted by score; brackets after the VANTAJ value give its 95\% bootstrap interval; small numbers give the rank. API: closed model; rule: rule-based metric; --: not stated. $^\dagger$Trained on the benchmark or its source data. $^v$Our LAVE score uses the question images; with text only, VANTAJ scores 70.35 and still ranks first.}\label{tab:fb_qa}
\end{table*}

\begin{table*}[p]\centering\scriptsize\setlength{\tabcolsep}{2.5pt}\renewcommand{\arraystretch}{1.0}
\begin{adjustbox}{max width=\textwidth}\begin{tabular}{>{\raggedright\arraybackslash}p{1.42in}@{\hspace{3pt}}r@{\hspace{4pt}}r|>{\raggedright\arraybackslash}p{1.42in}@{\hspace{3pt}}r@{\hspace{4pt}}r|>{\raggedright\arraybackslash}p{1.42in}@{\hspace{3pt}}r@{\hspace{4pt}}r}\toprule
System & Size & Score & System & Size & Score & System & Size & Score\\
\midrule
\multicolumn{9}{l}{\cellcolor{gray!15}\textbf{VAR test} (2025), acc., in-domain; VANTAJ 96.3\,[95.8, 96.8], rank 8/16; 15 published systems}\\
\addlinespace[1pt]
{\tiny 1}~xVerify-7B-I$^\dagger$ & 7B & 97.5 & {\tiny 7}~xVerify-0.5B-I$^\dagger$ & 0.5B & 96.8 & {\tiny 12}~Auto-J-13B & 13B & 68.1\\
{\tiny 2}~xVerify-32B-I$^\dagger$ & 32B & 97.4 & \cellcolor{green!12}{\tiny 8}~\textbf{VANTAJ (ours)} & \cellcolor{green!12}0.8B & \cellcolor{green!12}\textbf{96.3} & {\tiny 13}~Math-Verify & rule & 65.9\\
{\tiny 3}~xVerify-9B-I$^\dagger$ & 9B & 97.3 & {\tiny 9}~CompassJudger-1-32B & 32B & 91.7 & {\tiny 14}~JudgeLM-13B-v1.0 & 13B & 65.8\\
{\tiny 4}~xVerify-3B-Ib$^\dagger$ & 3B & 97.3 & {\tiny 10}~OpenCompass (rule) & rule & 79.6 & {\tiny 15}~JudgeLM-33B-v1.0 & 33B & 51.8\\
{\tiny 5}~xVerify-14B-Ia$^\dagger$ & 14B & 97.2 & {\tiny 11}~Prometheus-8x7B-v2.0 & 47B & 71.1 & {\tiny 16}~CompassJudger-1-14B & 14B & 51.4\\
{\tiny 6}~GPT-4o as judge & API & 97.0 & \textit{Frozen base} & 0.8B & \textit{70.3} &  & & \\
\midrule
\multicolumn{9}{l}{\cellcolor{gray!15}\textbf{VAR gen.} (2025), acc., in-domain; VANTAJ 95.9\,[95.4, 96.3], rank 7/16; 15 published systems}\\
\addlinespace[1pt]
{\tiny 1}~xVerify-14B-Ia$^\dagger$ & 14B & 96.7 & \cellcolor{green!12}{\tiny 7}~\textbf{VANTAJ (ours)} & \cellcolor{green!12}0.8B & \cellcolor{green!12}\textbf{95.9} & {\tiny 12}~Auto-J-13B & 13B & 71.3\\
{\tiny 2}~xVerify-32B-I$^\dagger$ & 32B & 96.6 & {\tiny 8}~xVerify-0.5B-I$^\dagger$ & 0.5B & 95.5 & {\tiny 13}~JudgeLM-13B-v1.0 & 13B & 65.6\\
{\tiny 3}~xVerify-9B-I$^\dagger$ & 9B & 96.4 & {\tiny 9}~CompassJudger-1-32B & 32B & 92.0 & {\tiny 14}~Math-Verify & rule & 55.5\\
{\tiny 4}~xVerify-7B-I$^\dagger$ & 7B & 96.4 & {\tiny 10}~OpenCompass (rule) & rule & 78.2 & {\tiny 15}~CompassJudger-1-14B & 14B & 51.2\\
{\tiny 5}~xVerify-3B-Ib$^\dagger$ & 3B & 96.2 & \textit{Frozen base} & 0.8B & \textit{73.5} & {\tiny 16}~JudgeLM-33B-v1.0 & 33B & 46.0\\
{\tiny 6}~GPT-4o as judge & API & 96.2 & {\tiny 11}~Prometheus-8x7B-v2.0 & 47B & 71.7 &  & & \\
\midrule
\multicolumn{9}{l}{\cellcolor{gray!15}\textbf{VerifyBench} (2025), acc., zero-shot; VANTAJ 94.9\,[94.0, 95.8], rank 11/33 among zero-shot systems; 32 published systems}\\
\addlinespace[1pt]
{\tiny 1}~CoSineVerifier-Tool-4B & 4B & 96.6 & {\tiny 12}~gpt-oss-20b & 21B & 94.8 & {\tiny 25}~Qwen3-4B & 4B & 92.0\\
{\tiny 2}~CompassVerifier-32B & 32B & 96.3 & {\tiny 14}~DeepSeek-V3-0324 & 671B & 94.8 & {\tiny 26}~xVerify-8B-I & 8B & 92.0\\
{\tiny 3}~o3 & API & 96.1 & {\tiny 15}~Qwen3-4B-Instruct-2507 & 4B & 94.7 & {\tiny 27}~xVerify-3B-Ia & 3B & 90.3\\
{\tiny 4}~GPT-4o & API & 96.0 & {\tiny 16}~Qwen3-235B-A22B-2507 & 235B & 94.4 & {\tiny 28}~Llama-4-Scout-17B-16E & 109B & 90.0\\
{\tiny 4}~Gemini-2.5-Flash & API & 96.0 & {\tiny 17}~Qwen3-30B-A3B & 30B & 94.0 & {\tiny 29}~CompassVerifier-3B & 3B & 90.0\\
{\tiny 6}~gpt-oss-120b & 117B & 95.8 & {\tiny 17}~Qwen3-8B & 8B & 94.0 & {\tiny 30}~phi-4 & 14B & 89.3\\
{\tiny 7}~Qwen3-32B & 32B & 95.8 & {\tiny 17}~Tencent-Qwen2.5-7B-RLVR & 7B & 94.0 & {\tiny 31}~Yi-1.5-9B-Chat & 9B & 87.7\\
{\tiny 8}~CoSineVerifier-32B & 32B & 95.7 & {\tiny 20}~Qwen3-235B-A22B & 235B & 93.8 & {\tiny 32}~xVerify-0.5B-I & 0.5B & 82.5\\
{\tiny 8}~CoSineVerifier-4B & 4B & 95.7 & {\tiny 21}~CompassVerifier-7B & 7B & 93.5 & {\tiny 33}~Qwen3-1.7B & 1.7B & 81.1\\
{\tiny 10}~DeepSeek-R1-0528 & 671B & 95.2 & {\tiny 22}~gpt-4o-2024-11-20 & API & 93.2 & \textit{Frozen base} & 0.8B & \textit{77.7}\\
\cellcolor{green!12}{\tiny 11}~\textbf{VANTAJ (ours)} & \cellcolor{green!12}0.8B & \cellcolor{green!12}\textbf{94.9} & {\tiny 23}~gpt-4o-mini & API & 92.8 &  & & \\
{\tiny 12}~Llama-3.3-70B & 70B & 94.8 & {\tiny 24}~Qwen2.5-72B-Instruct & 72B & 92.3 &  & & \\
\midrule
\multicolumn{9}{l}{\cellcolor{gray!15}\textbf{VerifyBench-Hard} (2025), acc., zero-shot; VANTAJ 86.9\,[84.7, 88.9], rank 14/30 among zero-shot systems; 29 published systems}\\
\addlinespace[1pt]
{\tiny 1}~CoSineVerifier-Tool-4B & 4B & 91.9 & {\tiny 11}~Qwen3-235B-A22B-2507 & 235B & 87.7 & {\tiny 23}~xVerify-8B-I & 8B & 83.1\\
{\tiny 2}~GPT-5 (reasoning) & API & 90.4 & {\tiny 13}~CompassVerifier-7B & 7B & 87.5 & {\tiny 24}~xVerify-3B-Ia & 3B & 82.7\\
{\tiny 3}~SCI-Verifier-8B (reasoning) & 8B & 90.3 & \cellcolor{green!12}{\tiny 14}~\textbf{VANTAJ (ours)} & \cellcolor{green!12}0.8B & \cellcolor{green!12}\textbf{86.9} & {\tiny 25}~DeepSeek-V3-0324 & 671B & 79.7\\
{\tiny 4}~CoSineVerifier-32B & 32B & 90.0 & {\tiny 15}~Qwen3-235B-A22B & 235B & 86.8 & {\tiny 26}~xVerify-0.5B-I & 0.5B & 78.1\\
{\tiny 5}~CompassVerifier-32B & 32B & 88.9 & {\tiny 16}~CompassVerifier-3B & 3B & 86.6 & {\tiny 27}~math-verify & rule & 76.0\\
{\tiny 5}~SCI-Verifier-4B & 4B & 88.9 & {\tiny 16}~DeepSeek-R1-0528 & 671B & 86.6 & {\tiny 28}~gpt-4o-2024-11-20 & API & 72.6\\
{\tiny 7}~Qwen3-30B-A3B-Instruct-2507 & 30B & 88.7 & {\tiny 18}~gpt-oss-20b & 21B & 85.9 & {\tiny 29}~Qwen3-4B & 4B & 72.4\\
{\tiny 7}~o3 & API & 88.7 & {\tiny 19}~CoSineVerifier-4B & 4B & 85.4 & {\tiny 30}~Tencent-Qwen2.5-7B-RLVR & 7B & 72.2\\
{\tiny 9}~Qwen3-30B-A3B-Thinking-2507 & 30B & 88.6 & {\tiny 20}~Llama-3.3-70B & 70B & 85.2 & \textit{Frozen base} & 0.8B & \textit{55.8}\\
{\tiny 10}~gpt-oss-120b & 117B & 87.9 & {\tiny 20}~Qwen2.5-72B-Instruct & 72B & 85.2 &  & & \\
{\tiny 11}~Gemini-2.5-Flash & API & 87.7 & {\tiny 20}~Qwen3-32B & 32B & 85.2 &  & & \\
\midrule
\multicolumn{9}{l}{\cellcolor{gray!15}\textbf{VerifierBench} (2025), domain-mean acc., zero-shot; VANTAJ 82.6\,[81.1, 84.0], rank 12/26 among zero-shot systems, 15/29 among all; 28 published systems}\\
\addlinespace[1pt]
{\tiny 1}~SCI-Verifier-8B & 8B & 93.0 & {\tiny 11}~CompassVerifier-3B$^\dagger$ & 3B & 85.0 & {\tiny 21}~xVerify-9B-C & 9B & 79.0\\
{\tiny 2}~SCI-Verifier-4B & 4B & 92.4 & {\tiny 12}~Qwen3-4B & 4B & 84.4 & {\tiny 22}~Tencent-Qwen2.5-7B-RLVR & 7B & 78.5\\
{\tiny 3}~GPT-5 & API & 91.8 & {\tiny 13}~gpt-oss-20b & 21B & 83.4 & {\tiny 23}~GPT-4o-2024-08-06 & API & 76.4\\
{\tiny 4}~CompassVerifier-32B$^\dagger$ & 32B & 90.8 & {\tiny 14}~Qwen2.5-72B-Instruct & 72B & 82.6 & {\tiny 24}~Qwen3-14B & 14B & 73.3\\
{\tiny 5}~Qwen3-30B-A3B-Thinking-2507 & 30B & 90.4 & \cellcolor{green!12}{\tiny 15}~\textbf{VANTAJ (ours)} & \cellcolor{green!12}0.8B & \cellcolor{green!12}\textbf{82.6} & {\tiny 25}~Qwen3-32B & 32B & 70.7\\
{\tiny 6}~Qwen3-30B-A3B-Instruct-2507 & 30B & 88.8 & {\tiny 16}~GPT-4.1-2025-04-14 & API & 81.1 & {\tiny 26}~Qwen2.5-32B-Instruct & 32B & 63.8\\
{\tiny 7}~Qwen3-235B-A22B & 235B & 88.4 & {\tiny 17}~xVerify-8B-I & 8B & 80.8 & {\tiny 27}~Qwen3-30B-A3B & 30B & 61.0\\
{\tiny 8}~Gemini-2.5-Flash & API & 87.6 & {\tiny 18}~Llama-3.3-70B & 70B & 79.8 & {\tiny 28}~Qwen2.5-7B-Instruct & 7B & 57.9\\
{\tiny 9}~CompassVerifier-7B$^\dagger$ & 7B & 87.5 & {\tiny 19}~xVerify-0.5B-I & 0.5B & 79.8 & {\tiny 29}~Qwen2.5-14B-Instruct & 14B & 57.4\\
{\tiny 10}~Qwen3-8B & 8B & 85.5 & {\tiny 20}~DeepSeek-V3-0324 & 671B & 79.1 & \textit{Frozen base} & 0.8B & \textit{50.3}\\
\midrule
\multicolumn{9}{l}{\cellcolor{gray!15}\textbf{AM MMLU-Pro} (2025), Scott's $\pi\times$100, zero-shot; VANTAJ 83.4\,[77.9, 88.6], rank 3/8 among zero-shot systems; 7 published systems}\\
\addlinespace[1pt]
{\tiny 1}~DeepSeek-V3-0324 matcher & 671B & 88.6 & {\tiny 4}~Qwen3-4B matcher & 4B & 82.9 & {\tiny 7}~o4-mini judge (no ref) & API & 62.3\\
{\tiny 2}~Llama-4-Scout matcher & 109B & 86.3 & {\tiny 5}~Qwen2.5-7B matcher & 7B & 76.8 & {\tiny 8}~MCQ & rule & 44.4\\
\cellcolor{green!12}{\tiny 3}~\textbf{VANTAJ (ours)} & \cellcolor{green!12}0.8B & \cellcolor{green!12}\textbf{83.4} & {\tiny 6}~Qwen3-1.7B matcher & 1.7B & 76.3 & \textit{Frozen base} & 0.8B & \textit{38.5}\\
\midrule
\multicolumn{9}{l}{\cellcolor{gray!15}\textbf{AM GPQA} (2025), Scott's $\pi\times$100, zero-shot; VANTAJ 78.6\,[71.2, 85.1], rank 6/8 among zero-shot systems; 7 published systems}\\
\addlinespace[1pt]
{\tiny 1}~Llama-4-Scout matcher & 109B & 91.7 & {\tiny 4}~Qwen2.5-7B matcher & 7B & 80.7 & {\tiny 7}~o4-mini judge (no ref) & API & 67.6\\
{\tiny 2}~DeepSeek-V3-0324 matcher & 671B & 90.4 & {\tiny 5}~Qwen3-1.7B matcher & 1.7B & 78.7 & \textit{Frozen base} & 0.8B & \textit{52.7}\\
{\tiny 3}~Qwen3-4B matcher & 4B & 86.7 & \cellcolor{green!12}{\tiny 6}~\textbf{VANTAJ (ours)} & \cellcolor{green!12}0.8B & \cellcolor{green!12}\textbf{78.6} & {\tiny 8}~MCQ & rule & 33.2\\
\bottomrule\end{tabular}\end{adjustbox}
\caption{\textbf{Reasoning verification.} All compared published systems, sorted by score; brackets after the VANTAJ value give its 95\% bootstrap interval; small numbers give the rank. API: closed model; rule: rule-based metric; --: not stated. $^\dagger$Trained on the benchmark or its source data.}\label{tab:fb_reasoning}
\end{table*}

\end{document}